%% file: main.tex
\documentclass{article}

\usepackage[T1]{fontenc}
\usepackage{microtype}
\usepackage{graphicx}
\usepackage{subcaption}
\usepackage{booktabs}
\usepackage{multirow}
\usepackage{hyperref}
\usepackage{xurl}

\usepackage[preprint]{icml2027}

\usepackage{amsmath}
\usepackage{amssymb}
\usepackage{mathtools}
\usepackage[capitalize,noabbrev]{cleveref}
\usepackage[table]{xcolor}
\usepackage{xspace}
\usepackage{listings}
\usepackage{enumitem}
\usepackage{float}
\usepackage{needspace}
\usepackage{tikz}
\usetikzlibrary{arrows.meta,positioning,calc,fit,backgrounds,patterns}

\setlist[itemize]{leftmargin=1.2em, topsep=3pt, itemsep=2pt, parsep=0pt, partopsep=0pt}

\newcommand{\ours}{JevBot\xspace}
\newcommand{\base}{Matilda Decision v1\xspace}
\newcommand{\rul}{RURL\xspace}

\newcommand{\tbd}{{\color{red}--}}

\newcommand{\kfrow}[4]{%
  {\footnotesize\textbf{#1}: ``#2'' (#3 keyframes)\par}\vspace{1.5pt}%
  \includegraphics[width=\linewidth]{figures/kf_#4.jpg}\par\vspace{4pt}}
\newcommand{\kfrowr}[2]{%
  {\footnotesize #1\par}\vspace{1.5pt}%
  \includegraphics[width=\linewidth]{figures/kf_#2.jpg}\par\vspace{4pt}}
\newcommand{\kfpair}[2]{%
  {\footnotesize\makebox[0.5057\linewidth][l]{\textbf{#1}: MuJoCo twin}\textbf{#1}: physical arm\par}\vspace{1pt}%
  \includegraphics[width=\linewidth]{figures/kf_s2r_#2_front.jpg}\par\vspace{2pt}%
  \includegraphics[width=\linewidth]{figures/kf_s2r_#2_wrist.jpg}\par\vspace{3pt}}

\definecolor{mcgreen}{HTML}{00C47C}     %
\definecolor{mcgreenD}{HTML}{00A36B}    %
\definecolor{mcink}{HTML}{007A50}       %
\colorlet{mcwash}{mcgreen!12!white}     %
\colorlet{mcmint}{mcgreen!28!white}
\definecolor{mcg900}{HTML}{111113}
\definecolor{mcg800}{HTML}{1E1E1E}
\definecolor{mcg700}{HTML}{2E2E2E}
\definecolor{mcg600}{HTML}{3D3D3D}
\definecolor{mcg500}{HTML}{4A4A50}
\definecolor{mcg450}{HTML}{6F6F6F}
\definecolor{mcg400}{HTML}{8A8A90}
\definecolor{mcg300}{HTML}{A8A8AD}
\definecolor{mcg200}{HTML}{CFCFCF}
\definecolor{mcg100}{HTML}{ECECEF}
\definecolor{mcg50}{HTML}{F1F1F3}
\definecolor{mcg25}{HTML}{F5F5F7}
\colorlet{codebg}{mcg25}
\colorlet{oursrow}{mcwash}
\colorlet{baserow}{mcg50}

\lstdefinestyle{prompt}{basicstyle=\ttfamily\footnotesize, columns=fullflexible, keepspaces=true, upquote=true, breaklines=true,
        breakatwhitespace=true, breakindent=0pt, backgroundcolor=\color{codebg}, frame=single, framerule=0pt, framesep=5pt,
        rulecolor=\color{codebg}, xleftmargin=5pt, xrightmargin=5pt, aboveskip=6pt, belowskip=6pt}

\newcommand{\ff}{\fontfamily{plxSans-TLF}\selectfont}
\newcommand{\fm}{\fontfamily{plxMono-TLF}\selectfont}
\newcommand{\fsb}{\fontseries{sb}\selectfont}
\tikzset{
  mcarr/.style={-{Stealth[length=4pt,width=4pt]}, line width=0.7pt, draw=mcg400},
  mcloop/.style={-{Stealth[length=3.5pt,width=3.5pt]}, line width=0.6pt, draw=mcg300, dash pattern=on 2pt off 1.6pt},
  mcrl/.style={-{Stealth[length=4pt,width=4pt]}, line width=0.8pt, draw=mcgreenD, dash pattern=on 2.4pt off 1.6pt},
  chip/.style={fill=mcg800, rounded corners=2.5pt, inner xsep=4pt, inner ysep=2.5pt, text=white, font=\fm\scriptsize},
  move/.style={-{Triangle[length=4.5pt,width=6pt]}, line width=1.8pt, draw=mcgreen},
}
\newcommand{\chev}[5]{%
  \fill[#4] (#1,#3+0.18) -- (#2,#3+0.18) -- (#2+0.15,#3) -- (#2,#3-0.18) -- (#1,#3-0.18) -- (#1+0.15,#3) -- cycle;
  \node[text=white, font=\ff\fsb\scriptsize] at ({(#1+#2)/2+0.07},#3) {#5};}
\newcommand{\statechip}[2]{\node[chip, font=\fm\footnotesize] at (#1,#2) {\{\,\}};}

\newcommand{\kfhead}[4]{%
  \begin{scope}[shift={(#1,#2)}]
    \foreach \r/\h/\t in {0/7/x,1/4/y,2/2/z,3/9/\phi,4/5/\theta,5/8/\psi} {
      \foreach \c in {0,...,11} {
        \pgfmathtruncatemacro{\p}{max(6,48-14*abs(\c-\h))}
        \fill[fill=mcgreen!\p!mcg600, rounded corners=0.5pt] (\c*#3, -\r*#4) rectangle ++(0.8*#3, -0.74*#4);
      }
      \fill[fill=mcgreen, rounded corners=0.5pt] (\h*#3, -\r*#4) rectangle ++(0.8*#3, -0.74*#4);
      \node[text=mcg300, font=\fm\tiny, anchor=east, inner sep=1pt] at (-0.03, -\r*#4-0.37*#4) {$\t$};
    }
    \foreach \r/\h/\t in {6/1/g,7/0/c} {
      \foreach \c in {0,1} {
        \pgfmathtruncatemacro{\p}{\c==\h ? 100 : 12}
        \fill[fill=mcgreen!\p!mcg600, rounded corners=0.5pt] (\c*6*#3, -\r*#4) rectangle ++(5.8*#3, -0.74*#4);
      }
      \node[text=mcg300, font=\fm\tiny, anchor=east, inner sep=1pt] at (-0.03, -\r*#4-0.37*#4) {$\t$};
    }
  \end{scope}}

\icmltitlerunning{JevBot: Embodied Decision Models as Efficient Robot-Use Agents}

\begin{document}

\twocolumn[
  \icmltitle{JevBot: Embodied Decision Models as Efficient Robot-Use Agents}

  \icmlsetsymbol{corr}{*}
  \icmlsetsymbol{lead}{\dag}
  \begin{icmlauthorlist}
    \icmlauthor{Tianshan Zhang}{pku}
    \icmlauthor{Arsh Chawla}{mc}
    \icmlauthor{Akira Zhao}{pku}
    \icmlauthor{Yue Yang}{mc,corr}
    \icmlauthor{Hao Tang}{pku,corr}
    \icmlauthor{Zeyu Zhang}{mc,lead}
  \end{icmlauthorlist}
  \icmlaffiliation{pku}{School of Computer Science, Peking University}
  \icmlaffiliation{mc}{Maincode Research}
  \icmlcorrespondingauthor{Yue Yang}{yue@maincode.com}
  \icmlcorrespondingauthor{Hao Tang}{bjdxtanghao@gmail.com}

  \icmlkeywords{robot-use agents, decision models, reinforcement learning, vision-language models, efficient inference}

  \vskip 0.2in
  {\begin{center}
  \begin{tikzpicture}[x=1cm, y=1cm]
    \useasboundingbox (0,0) rectangle (17.1,-6.05);
    \fill[mcg50, rounded corners=6pt] (0,0) rectangle (8.45,-3.1);
    \begin{scope}
      \clip[rounded corners=6pt] (0,0) rectangle (8.45,-3.1);
      \foreach \n/\i in {turn_tap/0,place_wine/1,push_buttons/2,stack_blocks/3}
        \node[anchor=north west, inner sep=0] at (0.01+\i*2.11,0) {\includegraphics[width=2.12cm]{figures/rlb_\n.png}};
    \end{scope}
    \foreach \i/\lab in {0/{kf 2 of 2},1/{kf 4 of 5},2/{kf 2 of 4},3/{kf 9 of 17}}
      \node[chip] at (1.065+\i*2.11,-2.6) {\lab};
    \node[anchor=north west, font=\ff\fsb\scriptsize, text=mcg500] at (0.16,-0.12) {Simulation};
    \fill[mcg50, rounded corners=6pt] (8.65,0) rectangle (17.1,-3.1);
    \begin{scope}
      \clip[rounded corners=6pt] (8.65,0) rectangle (17.1,-3.1);
      \foreach \obj/\i in {cube/0,carrot/1,banana/2,chili/3}
        \node[anchor=north west, inner sep=0] at (8.65+\i*2.11,0) {\includegraphics[height=2.12cm]{figures/rm_\obj.png}};
    \end{scope}
    \foreach \i/\idx in {0/4,1/4,2/5,3/5}
      \node[chip, fill=mcgreenD] at (9.715+\i*2.11,-2.6) {kf \idx\ of 5};
    \node[anchor=north west, font=\ff\fsb\scriptsize, text=mcg900, opacity=0.55, xshift=0.3pt, yshift=-0.3pt] at (8.81,-0.12) {Real robot};
    \node[anchor=north west, font=\ff\fsb\scriptsize, text=white] at (8.81,-0.12) {Real robot};
    \fill[mcg25, rounded corners=6pt] (0,-3.3) rectangle (6.72,-6.05);
    \node[anchor=north west, font=\ff\fsb\scriptsize, text=mcg800] at (0.18,-3.42) {Time per round \textcolor{mcg450}{\mdseries(s, lower is better)}};
    \draw[mcg300, line width=0.5pt] (1.85,-3.95) -- (1.85,-5.6);
    \foreach \v in {50,100,150,200} \draw[mcg100, line width=0.4pt] ({1.85+\v*0.02097},-3.95) -- ({1.85+\v*0.02097},-5.6);
    \foreach \v in {0,50,100,150,200} \node[font=\ff\tiny, text=mcg450] at ({1.85+\v*0.02097},-5.78) {\v};
    \foreach \y/\lab/\val/\col in {-4.2/{PEAR, xhigh}/217/mcg300,-4.75/{PEAR, low}/54.5/mcg300} {
      \node[anchor=east, font=\ff\scriptsize, text=mcg800] at (1.75,\y) {\lab};
      \fill[\col, rounded corners=1pt] (1.85,\y+0.15) rectangle ({1.85+\val*0.02097},\y-0.15);
    }
    \node[anchor=east, font=\ff\fsb\scriptsize, text=mcink] at (1.75,-5.3) {\ours};
    \fill[mcgreen, rounded corners=1pt] (1.85,-5.3+0.15) rectangle (1.97,-5.3-0.15);
    \node[anchor=east, font=\ff\fsb\scriptsize, text=mcg800] at ({1.85+217*0.02097-0.08},-4.2) {217\,s \ \textcolor{mcg600}{\mdseries 2445 tok.}};
    \node[anchor=west, font=\ff\fsb\scriptsize, text=mcg800] at ({1.85+54.5*0.02097+0.08},-4.75) {54.5\,s \ \textcolor{mcg450}{\mdseries 618 tok.}};
    \node[anchor=west, font=\ff\fsb\scriptsize, text=mcink] at (2.05,-5.3) {0.331\,s \ \textcolor{mcg450}{\mdseries 0 tok.}};
    \fill[mcg25, rounded corners=6pt] (6.92,-3.3) rectangle (13.64,-6.05);
    \node[anchor=north west, font=\ff\fsb\scriptsize, text=mcg800] at (7.1,-3.42) {RLBench-18 success \textcolor{mcg450}{\mdseries(\%, higher is better)}};
    \draw[mcg300, line width=0.5pt] (8.45,-3.88) -- (8.45,-5.68);
    \foreach \v in {20,40,60} \draw[mcg100, line width=0.4pt] ({8.45+\v*0.072},-3.88) -- ({8.45+\v*0.072},-5.68);
    \foreach \v in {0,20,40,60} \node[font=\ff\tiny, text=mcg450] at ({8.45+\v*0.072},-5.85) {\v};
    \foreach \y/\lab/\val in {-4.06/{DP}/17.3,-4.38/{ACT}/24.4} {
      \node[anchor=east, font=\ff\scriptsize, text=mcg800] at (8.35,\y) {\lab};
      \fill[mcg300, rounded corners=1pt] (8.45,\y+0.1) rectangle ({8.45+\val*0.072},\y-0.1);
      \node[anchor=west, font=\ff\scriptsize, text=mcg600] at ({8.45+\val*0.072+0.05},\y) {\val};
    }
    \draw[mcg200, line width=0.4pt, dash pattern=on 1.5pt off 1pt] (7.12,-4.6) -- (13.44,-4.6);
    \foreach \y/\lab/\val in {-4.82/{PEAR}/19.6,-5.14/{Fast-RUA}/18.2} {
      \node[anchor=east, font=\ff\scriptsize, text=mcg800] at (8.35,\y) {\lab};
      \fill[mcg300, rounded corners=1pt] (8.45,\y+0.1) rectangle ({8.45+\val*0.072},\y-0.1);
      \node[anchor=west, font=\ff\scriptsize, text=mcg600] at ({8.45+\val*0.072+0.05},\y) {\val};
    }
    \node[anchor=east, font=\ff\fsb\scriptsize, text=mcink] at (8.35,-5.46) {\ours};
    \fill[mcgreen, rounded corners=1pt] (8.45,-5.46+0.1) rectangle ({8.45+59.1*0.072},-5.46-0.1);
    \node[anchor=west, font=\ff\fsb\scriptsize, text=mcink] at ({8.45+59.1*0.072+0.05},-5.46) {59.1};
    \foreach \y/\num/\lab in {-3.3/{0}/{tokens generated},-4.26/{165$\times$}/{Faster than PEAR, low},-5.22/{0.331\,s}/{per round, one A800}} {
      \fill[white, draw=mcg200, line width=0.4pt, rounded corners=5pt] (13.84,\y) rectangle (17.1,\y-0.83);
      \fill[mcgreen] (13.84,\y-0.17) rectangle ++(0.055,-0.49);
      \node[anchor=north west, font=\ff\fsb\large, text=mcg900, inner sep=0] at (14.06,\y-0.1) {\num};
      \node[anchor=north west, font=\ff\scriptsize, text=mcg450, inner sep=0] at (14.06,\y-0.53) {\lab};
    }
  \end{tikzpicture}
  
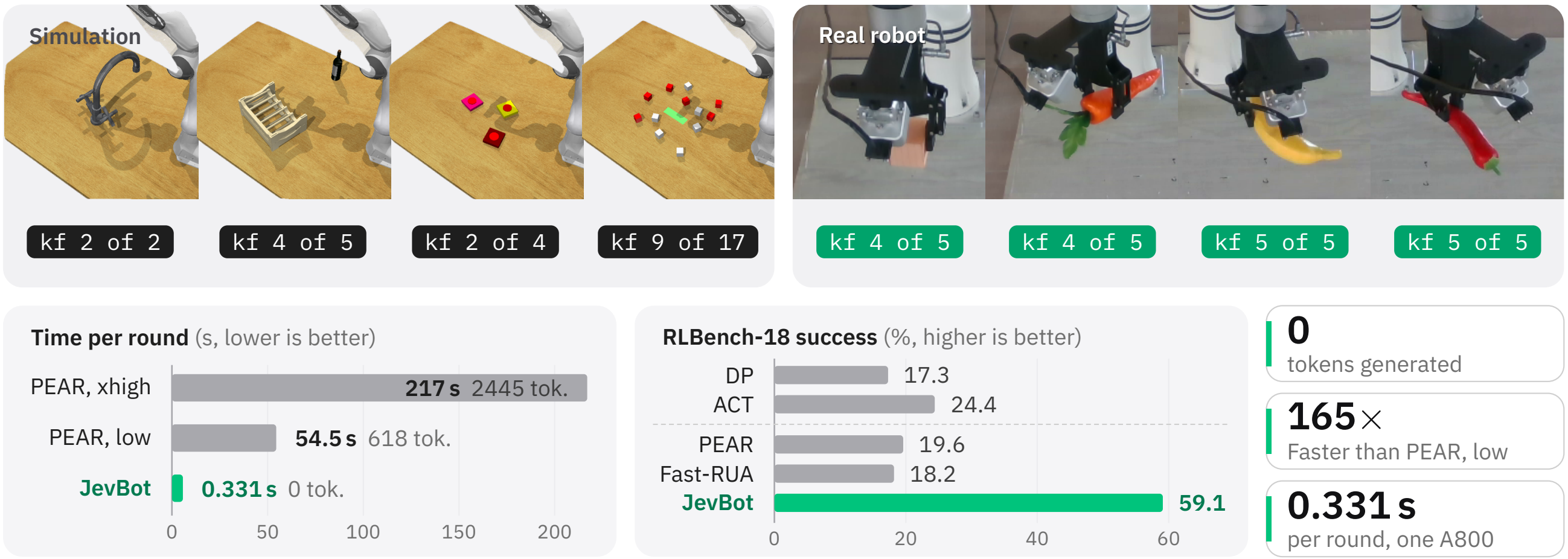
\captionof{figure}{\textbf{\ours is a robot-use agent built on a one-pass decision model.}
  In each round, the model answers eight choice questions about the next keyframe of the arm in one forward pass, without generating text, and a motion planner moves the arm to it.
  Top: keyframes in simulation and on the real robot (labels: keyframe index).
  Bottom: time per round on one A800 against PEAR~\citep{pear} and average success rate on RLBench-18.
  After adaptation in an RM75 digital twin, \ours succeeds in 100 of 120 physical trials (83.3\%).}
  \label{fig:teaser}
  \end{center}}
  \vskip 0.1in
]

\makeatletter
\ificmlshowauthors
\renewcommand{\printAffiliationsAndNotice}[1]{\global\icml@noticeprintedtrue%
  \stepcounter{@affiliationcounter}%
  {\let\thefootnote\relax\footnotetext{\raggedright\hspace*{-\footnotesep}%
      \forloop{@affilnum}{1}{\value{@affilnum} < \value{@affiliationcounter}}{
        \textsuperscript{\arabic{@affilnum}}\csname @affilname\the@affilnum\endcsname
      }.
      #1

      \ \\
      \Notice@String
    }
  }
}
\fi
\makeatother
\printAffiliationsAndNotice{\textsuperscript{*}Corresponding authors: yue@maincode.com, bjdxtanghao@gmail.com. \textsuperscript{\dag}Project lead. }

\begin{abstract}
Robot-use agents (RUAs) operate a robot in the way that computer-use agents operate a computer: a vision-language model observes the camera images and decides the next move.
However, recent RUAs reason for thousands of tokens before every move, so a single round takes seconds even on a datacenter GPU.
We present \ours, an RUA built on a decision model that generates no text: in each round, it answers eight choice questions about the next keyframe of the arm in one forward pass, and a motion planner moves the arm there.
To train a model that does not reason, we introduce robot-use reinforcement learning (\rul): after supervised training on keyframes from demonstrations, the model learns from its own rollouts in simulation with a binary task reward.
On RLBench-18, \ours reaches 59.1\% success at 0.331~s per round on one A800, and on a real robot it succeeds in 100 of 120 trials without any real-robot data.
\ificmlshowauthors
\href{https://github.com/AIGeeksGroup/JevBot}{Code} \&
\href{https://aigeeksgroup.github.io/JevBot}{Website}.
\fi
\end{abstract}

\begin{figure*}[t]
  \centering
  \begin{tikzpicture}[x=1cm, y=1cm]
    \chev{2.55}{5.55}{0}{mcg600}{Observe}
    \chev{5.75}{10.0}{0}{mcgreenD}{Decide}
    \chev{10.2}{13.15}{0}{mcg600}{Act}
    \chev{13.35}{16.9}{0}{mcg400}{Execute}

    \fill[mcg50, rounded corners=5pt] (0,-0.42) rectangle (17.1,-2.72);
    \node[anchor=west, font=\ff\fsb\footnotesize, text=mcg800, align=left] at (0.2,-1.45) {Reasoning\\[-1pt]RUA};
    \node[inner sep=0] (oa) at (3.55,-1.42) {\includegraphics[height=1.5cm]{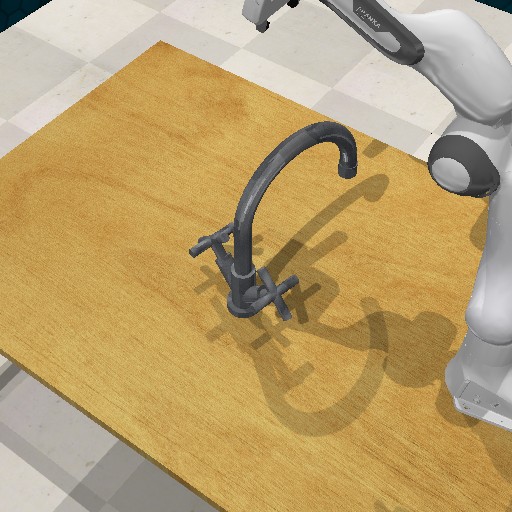}};
    \draw[mcg200, line width=0.4pt, rounded corners=2pt] (oa.south west) rectangle (oa.north east);
    \statechip{4.85}{-1.42}
    \draw[mcg300, line width=1pt] (6.05,-0.82) -- (6.05,-2.02);
    \node[anchor=north west, text width=3.75cm, align=left, font=\ff\itshape\scriptsize, execute at begin node={\hyphenpenalty=10000\exhyphenpenalty=10000}, text=mcg600, inner sep=0] at (6.22,-0.82)
      {``The tap is to the left of the gripper, so I first move left and then lower the gripper\ldots''};
    \foreach \x/\y/\w in {6.22/-1.72/0.16,6.42/-1.72/0.09,6.56/-1.72/0.09,6.69/-1.72/0.16,6.90/-1.72/0.05,6.99/-1.72/0.12,7.16/-1.72/0.07,7.27/-1.72/0.05,7.37/-1.72/0.07,7.48/-1.72/0.05,7.58/-1.72/0.09,7.71/-1.72/0.12,7.88/-1.72/0.07,7.99/-1.72/0.12,8.16/-1.72/0.16,8.36/-1.72/0.05,8.46/-1.72/0.16,8.66/-1.72/0.07,8.78/-1.72/0.05,8.88/-1.72/0.07,8.99/-1.72/0.12,9.15/-1.72/0.09,9.29/-1.72/0.07,9.40/-1.72/0.12,9.57/-1.72/0.07,9.68/-1.72/0.05,9.78/-1.72/0.07,6.22/-1.9/0.16,6.42/-1.9/0.16,6.63/-1.9/0.12,6.79/-1.9/0.07,6.91/-1.9/0.07,7.03/-1.9/0.05,7.12/-1.9/0.05,7.21/-1.9/0.07,7.33/-1.9/0.07,7.45/-1.9/0.07,7.56/-1.9/0.07,7.68/-1.9/0.09,7.81/-1.9/0.09,7.95/-1.9/0.07,8.06/-1.9/0.16,8.27/-1.9/0.07,8.38/-1.9/0.07,8.50/-1.9/0.07,8.61/-1.9/0.12,8.78/-1.9/0.09,8.91/-1.9/0.05,9.01/-1.9/0.09,9.14/-1.9/0.12,9.30/-1.9/0.07,9.42/-1.9/0.07,9.54/-1.9/0.09,9.67/-1.9/0.05}
      \fill[mcg200, rounded corners=0.4pt] (\x,\y) rectangle ++(\w,-0.1);
    \node[anchor=west, font=\ff\scriptsize, text=mcg450, inner sep=0] at (8.9,-2.15) {$\times$\,thousands};
    \node[fill=mcg800, rounded corners=3pt, inner sep=5pt, text=white, font=\fm\tiny, align=left] (aa) at (12.1,-1.42)
      {\{"x": 0.0, "y": 3.5,\\\ \,"z": -2.0, ...\}};
    \node[inner sep=0] (ea) at (15.5,-1.6) {\includegraphics[height=2.15cm]{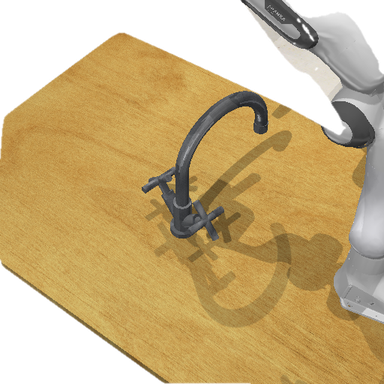}};
    \draw[mcarr] (5.3,-1.42) -- (5.85,-1.42);
    \draw[mcarr] (10.15,-1.42) -- (aa.west);
    \draw[mcarr] (aa.east) -- (14.1,-1.42);
    \draw[mcloop] (14.3,-2.48) -- (3.55,-2.48) -- (oa.south);
    \node[fill=mcg50, font=\ff\tiny, text=mcg400, inner sep=1.5pt] at (9.1,-2.48) {next round};

    \fill[white, draw=mcgreen, line width=0.9pt, rounded corners=5pt] (0,-2.92) rectangle (17.1,-5.22);
    \node[anchor=west, font=\ff\fsb\footnotesize, text=mcink, align=left] at (0.2,-3.95) {\ours\\[-1pt]{\ff\scriptsize\mdseries\color{mcg450}(ours)}};
    \node[inner sep=0] (ob) at (3.55,-3.92) {\includegraphics[height=1.5cm]{figures/rlb_obs_turn_tap.jpg}};
    \draw[mcg200, line width=0.4pt, rounded corners=2pt] (ob.south west) rectangle (ob.north east);
    \statechip{4.85}{-3.92}
    \fill[mcg800, rounded corners=4pt] (5.8,-3.07) rectangle (8.35,-4.82);
    \node[rotate=90, font=\ff\fsb\fontsize{5.6}{6.5}\selectfont, text=white, inner sep=0] at (6.03,-3.945) {Decision model};
    \kfhead{6.5}{-3.17}{0.135}{0.195}
    \node[anchor=west, font=\ff\fsb\scriptsize, text=mcink, align=left, inner sep=0] at (8.55,-3.72) {1 forward pass};
    \node[anchor=west, font=\ff\fsb\scriptsize, text=mcink, align=left, inner sep=0] at (8.55,-4.1) {0 tokens};
    \node[chip, minimum height=0.62cm, inner xsep=5pt, font=\fm\tiny, align=left] (ab) at (11.8,-3.92) {x\,118 y\,96 z\,64\\$\phi$\,72 $\theta$\,71 $\psi$\,9 g\,1 c\,0};
    \node[inner sep=0] (eb) at (15.5,-4.1) {\includegraphics[height=2.15cm]{figures/rlb_turn_tap.png}};
    \draw[move] ($(eb.south west)+(1.5,1.95)$) -- ++(0,-0.55);
    \draw[mcarr] (5.3,-3.92) -- (5.72,-3.92);
    \draw[mcarr] (10.15,-3.92) -- (ab.west);
    \draw[mcarr] (ab.east) -- node[pos=0.56, above, font=\ff\tiny, text=mcg500, inner sep=1.5pt] {planner} (14.1,-3.92);
    \draw[mcloop] (14.3,-4.98) -- (3.55,-4.98) -- (ob.south);
    \node[fill=white, font=\ff\tiny, text=mcg400, inner sep=1.5pt] at (9.1,-4.98) {next round};
  \end{tikzpicture}
  \caption{\textbf{One round of robot use.}
  (a) A reasoning RUA~\citep{pear} observes the camera views and the arm's state ($\{\,\}$), reasons in a chain of thought, and writes the next change of every quantity of the arm, which inverse kinematics and the arm's controller then execute.
  Its context holds every earlier round.
  (b) \ours observes four camera views (one shown), the measured pose and its last three keyframes, and its decision model answers eight choice questions in one forward pass.
  Rows are the bins of the next keyframe's $x$, $y$, $z$, roll ($\phi$), pitch ($\theta$) and yaw ($\psi$), the gripper state ($g$) and whether the motion may ignore collisions ($c$); brighter tiles have higher probability (12 of the 200 or 144 bins shown).
  A motion planner moves the arm to the chosen keyframe.}
  \label{fig:loop}
\end{figure*}

\section{Introduction}
\label{sec:intro}

Robot-use agents (RUAs) have recently become a promising direction for general-purpose robot control~\citep{isola,ora,pear}.
Similar to a computer-use agent (CUA) that operates a computer from screenshots~\citep{cua,claudecu}, an RUA uses a vision-language model (VLM) that observes the robot's camera images, reasons about the task, and outputs the next move of the robot.
Because the VLM operates the robot directly, an RUA can take advantage of the broad knowledge of a foundation model and follow instructions that it has never seen.

Recent RUAs train open-weight reasoning models with reinforcement learning (RL) in simulation, without demonstrations, and transfer them to real robots~\citep{pear}.
In each round, the model observes the scene, reasons in a chain of thought, and writes the next pose of the end effector.
However, the model reasons at length before every move.
It can generate thousands of thinking tokens per round, so a round takes seconds even on a datacenter GPU, and shorter reasoning lowers the cost but also the success rate~\citep{pear}.
A robot that waits several seconds before each small move is slow to complete a task, and the cost grows with the number of rounds.

The output of each round is, however, small.
An action in such a protocol changes a few named quantities of the robot, such as the position of the end effector or the width of the gripper, by a few centimeters or radians.
Choosing such an action is closer to answering a multiple-choice question than to writing a long answer.
Decision models are trained for exactly this kind of question: given an input and a list of options, they return a probability for every option in a single forward pass, without generating text~\citep{matildadecision,matildajev}.
Hence, we ask whether a decision model can serve as a robot-use agent.

We introduce \ours, a robot-use agent built on the decision model \base~\citep{matildadecision}.
In each round, \ours observes four camera views, the measured pose of the arm and its last three keyframes, and answers eight choice questions in one forward pass: the bin of each coordinate of the next keyframe of the end effector, whether the gripper is open, and whether the motion may ignore collisions (\cref{fig:loop}).
A motion planner outside the model moves the arm to the keyframe, and the model then receives the next observation.
We provide no perception tools or skill libraries, so the model itself has to locate the objects and choose where the arm goes next.
We train \ours in simulation in two stages.
It first learns from keyframes of demonstrations, and robot-use reinforcement learning (\rul) then improves it with a binary reward for task success and advantages normalized within groups of episodes that share a task and an initial state.
Because each round is a single forward pass, the policy gradient of a round is the gradient of the log-probability of eight choices, rather than of thousands of generated tokens.

Our main findings are as follows:
\begin{itemize}
  \item \textbf{One forward pass per round.} \ours generates no tokens.
    A round of the decision model takes 0.331~s on one A800 with 601 input tokens, more than 600 times less than the 217~s PEAR takes for a training-effort round on the same GPU.
  \item \textbf{Keyframes and RL.} \ours reaches 59.1\% on RLBench-18~\citep{rlbench}.
  Supervised training on demonstration keyframes reaches 53.6\%, \rul adds 5.5 points, and single-quantity step options reach at most 12.9\%.
  \item \textbf{Sim-to-real transfer.} Without any real-robot data, \ours succeeds in 100 of 120 trials on a real robot.
\end{itemize}

\section{Related Work}
\label{sec:related}

\textbf{Robot-use agents.}
Frontier VLMs such as GPT-6 Astra~\citep{gpt6astra} and Claude Fable 5.2~\citep{fable52} have been used as RUAs in simulation and on real robots~\citep{isola,robodojo,robolab}.
Many recent works build RUA harnesses that provide perception tools, skill libraries or motion primitives, including ORA~\citep{ora}, ASPIRE~\citep{aspire}, Harness VLA~\citep{rpent}, OpenRUA~\citep{openrua} and PyRUA-Lean~\citep{pyrualean}.
Concurrent work also trains open-weight models inside such harnesses~\citep{captain,agenticroborl,zap}.
PEAR~\citep{pear} trains an open-weight reasoning model with RL in simulation, without a harness or demonstrations, and transfers it to a real robot.
\ours also learns robot use with RL in simulation, but it starts from demonstrations, acts through keyframes, and replaces the text-generating model with a decision model that chooses each keyframe in one forward pass.

\textbf{Decision models and agentic RL.}
Decision models answer a question with a fixed list of options by scoring every option in one forward pass, without generating text~\citep{matildadecision,matildajev}.
\base is a multimodal decision model of this kind that answers choice, yes/no and score questions about text, JSON and images~\citep{matildadecision}.
Agentic RL trains a model to act over many turns in an environment.
Computer-use agents are trained with RL on computer tasks~\citep{cua,operatorcard,uitars2}, and open-weight agents have been trained with online multi-turn RL on devices~\citep{digirl}, on the web~\citep{webrl} and on desktop operating systems~\citep{uitars2}.
RL with verifiable rewards is also widely used to train long chains of thought~\citep{deepseekmath,deepseekr1,dapo}.
RL on a new task erodes a model's other skills less than supervised fine-tuning does~\citep{rlrazor}, and it generalizes better~\citep{sftmemorizes}.
\ours applies agentic RL to a decision model, where each action of a multi-turn episode is a set of choices among fixed bins, made in one forward pass.

\textbf{Vision-language-action models.}
VLAs fine-tune a VLM on robot demonstrations and output actions directly, either as discrete action tokens~\citep{rt2,openvla} or as continuous actions from a flow or diffusion head~\citep{pi0,pi05}.
Recent VLAs add spatial reasoning~\citep{molmoact}, smaller backbones~\citep{nora}, cross-embodiment training~\citep{xvla} or 3D inputs~\citep{bridgevla}.
These models are trained by imitation on task-specific demonstrations and often struggle to follow new instructions~\citep{rl4vla,liberopro,liberoplus}.
\ours is closest to keyframe policies such as PerAct~\citep{peract} and RVT~\citep{rvt}, which also predict the next keyframe and leave the motion to a planner.
Unlike them, it observes only RGB images, keeps the input format of a decision model, and is further trained with RL rather than by imitation alone.

\begin{figure}[t]
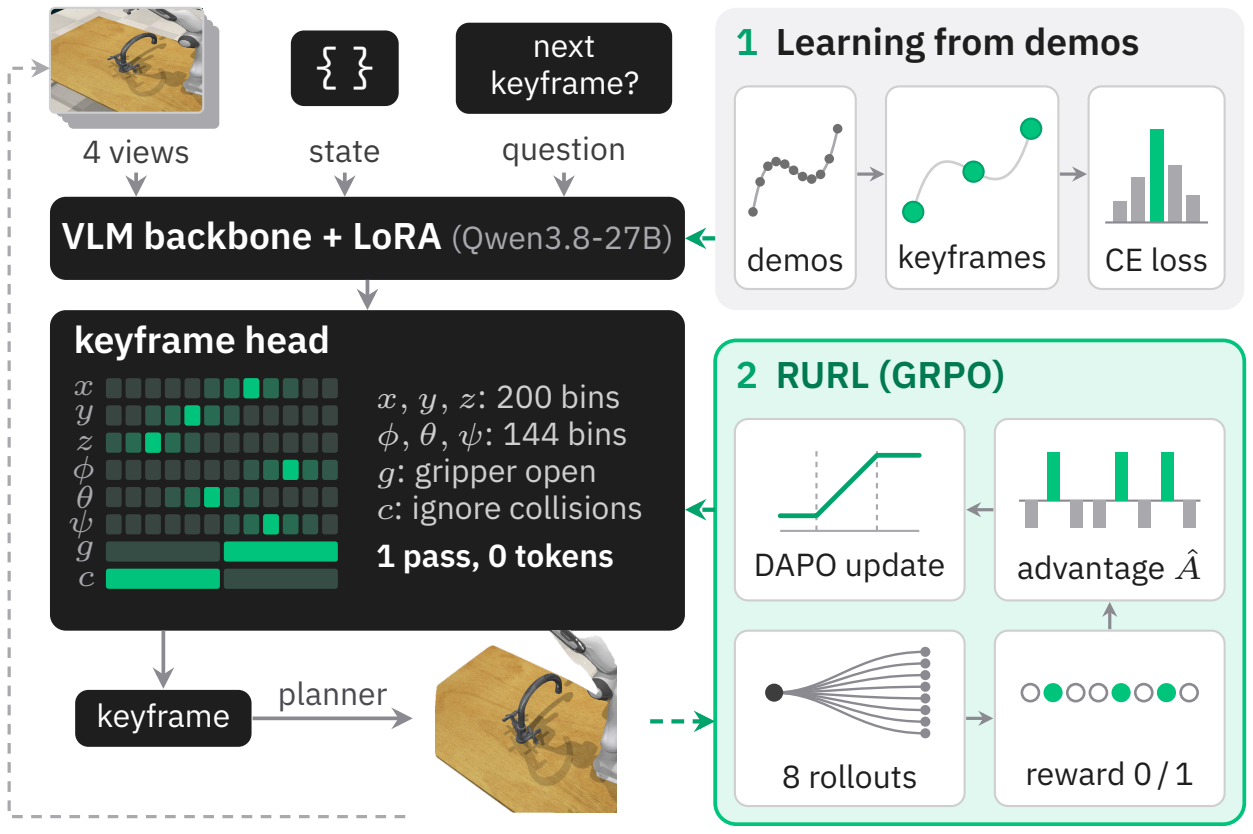

  \centering
  \begin{tikzpicture}[x=1cm, y=1cm]
    \useasboundingbox (-0.3,0.62) rectangle (7.95,-4.95);
    \foreach \d in {0.12,0.08,0.04} \fill[mcg300, rounded corners=1pt] (0.05+\d,0.5-\d) rectangle ++(1.0,-0.68);
    \node[inner sep=0, anchor=north west] (img) at (0.05,0.5) {\includegraphics[width=1.0cm,height=0.68cm]{figures/rlb_obs_turn_tap.jpg}};
    \draw[mcg200, line width=0.4pt, rounded corners=1pt] (img.south west) rectangle (img.north east);
    \node[font=\ff\fontsize{6}{7}\selectfont, text=mcg600] at (0.62,-0.45) {4 views};
    \node[chip, font=\fm\footnotesize, minimum height=0.5cm] (st) at (2.0,0.1) {\{\,\}};
    \node[font=\ff\fontsize{6}{7}\selectfont, text=mcg600] at (2.0,-0.45) {state};
    \node[chip, font=\ff\tiny, minimum height=0.5cm, text width=1.15cm, align=center] (q) at (3.45,0.1) {next keyframe?};
    \node[font=\ff\fontsize{6}{7}\selectfont, text=mcg600] at (3.45,-0.45) {question};
    \fill[mcg800, rounded corners=3pt] (0.05,-0.75) rectangle (4.25,-1.3);
    \node[font=\ff\fsb\scriptsize, text=white] at (2.15,-1.025) {VLM backbone + LoRA \textcolor{mcg300}{\mdseries\tiny(Qwen3.8-27B)}};
    \foreach \x in {0.62,2.0,3.45} \draw[mcarr] (\x,-0.59) -- (\x,-0.75);
    \fill[mcg800, rounded corners=3pt] (0.05,-1.5) rectangle (4.25,-3.62);
    \draw[mcarr] (2.15,-1.3) -- (2.15,-1.5);
    \node[anchor=north west, font=\ff\fsb\scriptsize, text=white, inner sep=0] at (0.2,-1.6) {keyframe head};
    \kfhead{0.42}{-1.95}{0.13}{0.18}
    \node[anchor=north west, font=\ff\tiny, text=mcg200, align=left, inner sep=0] at (2.2,-1.98) {$x, y, z$: 200 bins\\[0pt]$\phi, \theta, \psi$: 144 bins\\[0pt]$g$: gripper open\\[0pt]$c$: ignore collisions\\[2pt]\textcolor{white}{\fsb 1 pass, 0 tokens}};
    \node[chip, font=\ff\tiny] (kf) at (0.8,-4.2) {keyframe};
    \draw[mcarr] (0.8,-3.62) -- (kf.north);
    \node[inner sep=0] (sc) at (3.2,-4.22) {\includegraphics[height=1.2cm]{figures/rlb_turn_tap.png}};
    \draw[mcarr] (kf.east) -- node[above, font=\ff\tiny, text=mcg500, inner sep=1pt] {planner} (2.45,-4.2);
    \draw[mcloop] (2.4,-4.85) -- (-0.22,-4.85) -- (-0.22,0.1) -- (0.05,0.1);
    \tikzset{blk/.style={fill=white, draw=mcg200, line width=0.4pt, rounded corners=2.5pt},
             blab/.style={font=\ff\fontsize{6}{7}\selectfont, text=mcg800, inner sep=0},
             barr/.style={-{Stealth[length=2.8pt,width=2.8pt]}, line width=0.6pt, draw=mcg400}}
    \fill[mcg50, rounded corners=4pt] (4.45,0.5) rectangle (7.95,-1.5);
    \node[anchor=north west, font=\ff\fsb\scriptsize, text=mcg800, inner sep=0] at (4.58,0.38) {\textcolor{mcgreenD}{1}\ \ Learning from demos};
    \fill[blk] (4.58,-0.02) rectangle (5.38,-1.36);
    \fill[blk] (5.58,-0.02) rectangle (6.72,-1.36);
    \fill[blk] (6.92,-0.02) rectangle (7.82,-1.36);
    \draw[barr] (5.39,-0.6) -- (5.57,-0.6);
    \draw[barr] (6.73,-0.6) -- (6.91,-0.6);
    \draw[mcg300, line width=0.5pt] (4.7,-0.85) .. controls (4.85,0.0) and (5.08,-1.15) .. (5.26,-0.3);
    \foreach \t in {0,0.1,...,1.01} {
      \path (4.7,-0.85) .. controls (4.85,0.0) and (5.08,-1.15) .. (5.26,-0.3) coordinate[pos=\t] (pp);
      \fill[mcg450] (pp) circle (0.9pt);
    }
    \node[blab] at (4.98,-1.16) {demos};
    \draw[mcg200, line width=0.5pt] (5.76,-0.85) .. controls (5.98,0.0) and (6.3,-1.15) .. (6.54,-0.3);
    \foreach \t in {0,0.52,1} {
      \path (5.76,-0.85) .. controls (5.98,0.0) and (6.3,-1.15) .. (6.54,-0.3) coordinate[pos=\t] (pp);
      \fill[mcgreen, draw=mcgreenD, line width=0.4pt] (pp) circle (1.9pt);
    }
    \node[blab] at (6.15,-1.16) {keyframes};
    \foreach \i/\h in {0/0.14,1/0.3,2/0.62,3/0.38,4/0.18} \fill[mcg300] (7.085+\i*0.12,-0.92) rectangle ++(0.09,\h);
    \fill[mcgreen] (7.085+2*0.12,-0.92) rectangle ++(0.09,0.62);
    \draw[mcg400, line width=0.4pt] (7.03,-0.92) -- (7.71,-0.92);
    \node[blab] at (7.37,-1.16) {CE loss};
    \fill[mcwash, draw=mcgreen, line width=0.7pt, rounded corners=4pt] (4.45,-1.7) rectangle (7.95,-4.9);
    \node[anchor=north west, font=\ff\fsb\scriptsize, text=mcink, inner sep=0] at (4.58,-1.82) {\textcolor{mcgreenD}{2}\ \ \rul (GRPO)};
    \fill[blk] (4.58,-2.22) rectangle (6.1,-3.42);
    \fill[blk] (6.3,-2.22) rectangle (7.82,-3.42);
    \fill[blk] (4.58,-3.62) rectangle (6.1,-4.78);
    \fill[blk] (6.3,-3.62) rectangle (7.82,-4.78);
    \draw[barr] (6.11,-4.2) -- (6.29,-4.2);
    \draw[barr] (7.06,-3.61) -- (7.06,-3.43);
    \draw[barr] (6.29,-2.82) -- (6.11,-2.82);
    \foreach \i in {0,...,7} {
      \draw[mcg400, line width=0.45pt] (4.84,-4.03) .. controls (5.2,-4.03) and (5.38,{-3.76-\i*0.077}) .. (5.84,{-3.76-\i*0.077});
      \fill[mcg400] (5.84,{-3.76-\i*0.077}) circle (0.95pt);
    }
    \fill[mcg600] (4.84,-4.03) circle (1.7pt);
    \node[blab] at (5.34,-4.58) {8 rollouts};
    \foreach \i in {0,2,3,5,7} \draw[mcg400, line width=0.5pt, fill=white] (6.535+\i*0.15,-4.03) circle (1.6pt);
    \foreach \i in {1,4,6} \fill[mcgreen] (6.535+\i*0.15,-4.03) circle (1.8pt);
    \node[blab] at (7.06,-4.58) {reward 0\,/\,1};
    \draw[mcg400, line width=0.4pt] (6.46,-2.76) -- (7.66,-2.76);
    \foreach \i in {0,2,3,5,7} \fill[mcg300] (6.5+\i*0.15,-2.76) rectangle ++(0.08,-0.18);
    \foreach \i in {1,4,6} \fill[mcgreen] (6.5+\i*0.15,-2.76) rectangle ++(0.08,0.32);
    \node[blab] at (7.06,-3.2) {advantage $\hat{A}$};
    \draw[mcg300, line width=0.4pt] (4.88,-2.96) -- (5.8,-2.96);
    \foreach \x in {5.12,5.52} \draw[mcg300, line width=0.4pt, dash pattern=on 1pt off 1pt] (\x,-2.96) -- (\x,-2.4);
    \draw[mcgreenD, line width=0.9pt, line cap=round, line join=round] (4.88,-2.86) -- (5.12,-2.86) -- (5.52,-2.46) -- (5.8,-2.46);
    \node[blab] at (5.34,-3.2) {DAPO update};
    \draw[mcrl] (4.45,-1.025) -- (4.25,-1.025);
    \draw[mcrl] (4.45,-2.82) -- (4.25,-2.82);
    \draw[mcrl] (4.02,-4.22) -- (4.45,-4.22);
  \end{tikzpicture}
  \caption{\textbf{Architecture and training of \ours.}
  The decision model reads four camera views, the JSON state and a question, and its keyframe head answers eight choice questions about the next keyframe in one forward pass.
  A motion planner moves the arm to the keyframe, and the next round starts from the new observation.
  \ours is first trained with a cross-entropy loss on keyframes from demonstrations.
  It is then trained with \rul on its own rollouts in simulation: groups of eight rollouts from one initial state, a binary reward, the group-normalized advantage of GRPO and the clipped update of DAPO.}
  \label{fig:method}
\end{figure}

\section{\ours}
\label{sec:method}

Our goal is to train a decision model in simulation to use a real robot.
We first describe the decision model and how it answers a choice question.
We then present the keyframe protocol through which it operates a robot, and the two stages with which we train it.

\subsection{Decision model}
\label{sec:decision}

A text-generating VLM answers a question by decoding tokens one by one.
For a question with a fixed list of answers, this spends compute on text that the answer does not need.
A decision model instead scores every answer at once.
We build on \base~\citep{matildadecision}, a 27B multimodal decision model whose backbone is the VLM Qwen3.8-27B~\citep{qwen38}.
It accepts text or JSON together with images, and answers three types of questions: a choice among up to 255 options, a yes/no question and an ordered score.

\paragraph{Readout.}
The input $x$ consists of the images, the state, the question and the list of options, each labeled with a short code (A, B, \ldots).
Let $h(x)$ be the backbone's last hidden state at the final position, and let $w_k$ be the row of the output layer for the code of option $k$.
The probability of option $a$ among the $K$ options of the question is:
\begin{equation}
  \pi_\theta(a \mid x) = \frac{\exp\bigl(w_a^\top h(x) / T\bigr)}{\sum_{k=1}^{K} \exp\bigl(w_k^\top h(x) / T\bigr)} ,
  \label{eq:readout}
\end{equation}
where $T$ is a temperature calibrated on held-out questions and codes beyond the first $K$ are masked out.
Hence, one forward pass returns a calibrated distribution over all options, and the model generates no tokens.

\paragraph{Keyframe head.}
A robot action needs several numbers at once, and each of them can take more values than the 255 codes of the readout.
Hence, we keep the backbone and the input format of \base and replace its readout with a \emph{keyframe head}, a linear layer on $h(x)$ that answers $M = 8$ choice questions in the same forward pass.
Question $m$ has $K_m$ options, and its distribution is
\begin{equation}
  \pi_\theta\bigl(a^{(m)} \mid x\bigr) = \operatorname{softmax}\bigl(W_m h(x) + b_m\bigr)_{a^{(m)}} ,
  \label{eq:head}
\end{equation}
where $W_m$ and $b_m$ are the rows of the head for question $m$.
A keyframe $a = (a^{(1)}, \dots, a^{(M)})$ has probability $\pi_\theta(a \mid x) = \prod_m \pi_\theta(a^{(m)} \mid x)$, so one forward pass still returns the whole distribution, and the model generates no tokens.

\subsection{Keyframe robot-use protocol}
\label{sec:protocol}

In existing robot-use protocols~\citep{pear}, an action is a JSON object that gives the change of every quantity of the robot, and the model writes it after a chain of thought.
A decision model cannot write such an object, but it can choose each of its values from a list.
We also find that small changes of single quantities lead to long episodes that a policy learns poorly (\cref{tab:abl-interface}).
Hence, we introduce a \emph{keyframe protocol}, in which an action is the next keyframe of the end effector, chosen from discrete bins, and a motion planner moves the arm there.

\paragraph{Actions.}
A keyframe is an absolute pose of the end effector together with a gripper state, as in keyframe policies for manipulation~\citep{peract}.
Its position is discretized into 200 bins along each axis of a 1~m workspace, so a bin is 0.5~cm, and its orientation into 144 bins of 2.5$^\circ$ for each Euler angle (\cref{app:codebook}).
Two more questions choose whether the gripper is open after the move and whether the planner may ignore collisions.
No option names an object, a grasp or a skill, so the model has to infer from the images where the arm should go.

\paragraph{Observations.}
In each round, the state is a JSON object with the instruction, the index of the keyframe, the measured pose of the end effector, the measured width of the gripper and the last three keyframes as bins (\cref{app:prompts}).
Four camera views at 256$\times$256 pixels, from the front, the left and right shoulders and the wrist, are attached to the same request, which holds about 0.6k tokens.
The state contains no object poses, goals or success signals.

\paragraph{Execution.}
A motion planner outside the model plans a path to the chosen keyframe and executes it, and the gripper then opens or closes.
If no path exists, the arm stays where it is and the episode continues.
An episode ends when the environment reports success or termination, or after 25 keyframes.
Because the planner and the controller stay outside the model, only the cameras and the description of the robot change between simulation and the real robot.

\subsection{Training}
\label{sec:rurl}

We train \ours in simulation in two stages: supervised learning on keyframes from demonstrations, then robot-use reinforcement learning.
In both stages, we train low-rank adapters (LoRA) on the backbone together with the keyframe head.

\paragraph{Learning from demonstrations.}
For every training episode, the simulator generates a demonstration, and we extract its keyframes with the rule of PerAct~\citep{peract}: the frames where the gripper changes or the arm stops.
We replay the discretized keyframes with the motion planner and keep the episodes that still succeed, so that every training keyframe is reachable under the protocol.
The model then learns to predict each keyframe from the observation before it, with a cross-entropy loss on each of the eight questions.

\paragraph{Robot-use reinforcement learning.}
We then train the policy with RL on robot tasks in simulation, as in prior work on RUAs~\citep{pear}.
Let $\tau = (o_1, a_1, \dots, o_T, a_T)$ denote an episode, where $o_t$ is the observation of round $t$ and $a_t$ the chosen keyframe.
The policy samples each of the eight choices of $a_t$ from the keyframe head among its five most likely bins, and the reward $R(\tau)$ is 1 if the simulator reports success by the end of the episode and 0 otherwise.
We use the group-normalized advantages of GRPO~\citep{deepseekmath}: we sample $G = 8$ episodes $\tau_1, \dots, \tau_G$ that share a task and an initial state and set
\begin{equation}
  \hat{A}_i = \frac{R(\tau_i) - \operatorname{mean}_j R(\tau_j)}{\operatorname{std}_j R(\tau_j) + \epsilon} ,
  \label{eq:advantage}
\end{equation}
where $\epsilon$ is a small constant.
As in DAPO~\citep{dapo}, groups in which every episode succeeds or every episode fails are discarded because their advantages are zero.
Every round of an episode receives the advantage of that episode, and the loss is the clipped objective of DAPO, averaged over all rounds:
\begin{equation}
  \begin{aligned}
    \mathcal{L}(\theta) &= - \frac{1}{\sum_i T_i} \sum_{i=1}^{G} \sum_{t=1}^{T_i} \ell_{i,t}(\theta) , \\
    \ell_{i,t}(\theta) &= \min\bigl(r_{i,t} \hat{A}_i,\ \operatorname{clip}(r_{i,t}, 1 - \epsilon_{\mathrm{low}}, 1 + \epsilon_{\mathrm{high}})\, \hat{A}_i\bigr) ,
  \end{aligned}
  \label{eq:loss}
\end{equation}
where $r_{i,t} = \pi_\theta(a_{i,t} \mid x_{i,t}) / \pi_{\theta_{\mathrm{old}}}(a_{i,t} \mid x_{i,t})$ is the ratio to the policy that collected the batch, and $\epsilon_{\mathrm{high}} = 0.28 > \epsilon_{\mathrm{low}} = 0.2$.
We reuse each batch for two epochs of four minibatch updates and use no KL penalty.
We sample the training tasks in proportion to $p(1-p)$, where $p$ is a running estimate of the task's success rate, so that more groups have non-zero advantages.

\paragraph{Cost of a round.}
In a text-generating RUA, the gradient of a round runs over every generated token of its reasoning and its action, and the context grows with every round.
In \ours, a round contributes the log-probability of one keyframe, and the request holds only the last three keyframes, so its length stays at about 0.6k tokens.
Rollouts therefore need one forward pass per round and no decoding, which makes both training and deployment cheap.

\section{Experiments}
\label{sec:experiments}

\subsection{Implementation Details}
\label{sec:implementation}

\paragraph{Training.}
We train \ours from \base~\citep{matildadecision} on the 18 tasks of RLBench~\citep{rlbench}, entirely in simulation.
Supervised training uses 1000 demonstrations per task, which give 97k keyframes after the replay check, and takes 8.5 hours on four B200 GPUs.
\rul then runs for 40 updates in about 9 hours on the same GPUs; each update uses at least 16 groups of eight episodes with non-zero advantages.
\Cref{app:training} gives the full configuration.

\paragraph{Evaluation.}
On RLBench-18~\citep{rlbench}, we report the success rate on each of its 18 tasks and the average over tasks, with 25 episodes per task from initial states that are not used for training, as in prior work.
For \ours, we report the mean and standard deviation over four evaluations with different test seeds.
On the real robot, a RealMan RM75 with an Inspire EG2-4C2 parallel gripper and front (D435) and wrist (D405) cameras, we run 30 trials per object. Failure means not lifting the target or dropping it before the trial ends.
An episode fails when it reaches 25 keyframes without success.
We compare with image-to-action policies, 3D keyframe policies, vision-language-action models (VLAs) and robot-use agents (RUAs), which \cref{app:baselines} describes, and report the untrained decision models in \cref{app:untrained}.

\begin{table*}[t]
\centering
\small
\setlength{\tabcolsep}{4pt}
\renewcommand{\arraystretch}{1.1}
\caption{\textbf{Success rate (\%) on RLBench-18~\citep{rlbench}.} Rows are grouped into image-to-action policies, 3D keyframe policies, vision-language-action models (VLAs) and robot-use agents. Results of the other policies and BridgeVLA and the ``Avg.\ Rank'' values are those reported in BridgeVLA's comparison~\citep{bridgevla} across all 18 tasks, where lower ranks are better and ``--'' denotes an unreported rank; the results of SAM2Act and ActiveVLA are copied from their papers. 3D DA denotes 3D Diffuser Actor. PEAR and Fast-RUA do not report RLBench-18 results. \tbd marks results that are not yet available. \ours's results are the mean $\pm$ std over four evaluations with different test seeds, each with 25 episodes per task. Bold marks the best result among the robot-use agents. The untrained decision models are reported in \cref{app:untrained}.}
\label{tab:rlbench}
\resizebox{\linewidth}{!}{%
\begin{tabular}{l*{10}{c}}
\toprule
& \multicolumn{2}{c}{Overall}
& \multicolumn{8}{c}{Task Success Rate (\%)} \\
\cmidrule(lr){2-3}\cmidrule(lr){4-11}

Models
& \shortstack{Avg.\\SR (\%) $\uparrow$}
& \shortstack{Avg.\\Rank $\downarrow$}
& \shortstack{Close\\Jar}
& \shortstack{Drag\\Stick}
& \shortstack{Insert\\Peg}
& \shortstack{Meat off\\Grill}
& \shortstack{Open\\Drawer}
& \shortstack{Place\\Cups}
& \shortstack{Place\\Wine}
& \shortstack{Push\\Buttons} \\
\midrule
\multicolumn{11}{l}{\textit{Image-to-Action Policies}} \\

Image-BC (CNN)~\citep{bcz}
& 1.3 & 11.72
& 0.0 & 0.0 & 0.0 & 0.0 & 0.0 & 4.0 & 0.0 & 0.0 \\

Image-BC (ViT)~\citep{bcz}
& 1.3 & 12.19
& 0.0 & 0.0 & 0.0 & 0.0 & 0.0 & 0.0 & 0.0 & 0.0 \\

DP~\citep{diffusionpolicy}
& 17.33 & --
& 0.0 & 0.0 & 0.0 & 16.0 & 44.0 & 0.0 & 56.0 & 0.0 \\

ACT~\citep{act}
& 24.44 & --
& 0.0 & 0.0 & 0.0 & 32.0 & 52.0 & 0.0 & 56.0 & 32.0 \\

CoA~\citep{coa}
& 37.33 & --
& 0.0 & 0.0 & 0.0 & 88.0 & 88.0 & 0.0 & 80.0 & 28.0 \\

\midrule
\multicolumn{11}{l}{\textit{3D Keyframe Policies}} \\
C2F-ARM-BC~\citep{c2farm}
& 20.1 & 10.72
& 24.0 & 24.0 & 4.0 & 20.0 & 20.0 & 0.0 & 8.0 & 72.0 \\

HiveFormer~\citep{hiveformer}
& 45.3 & 8.47
& 52.0 & 76.0 & 0.0 & 100.0 & 52.0 & 0.0 & 80.0 & 84.0 \\

PolarNet~\citep{polarnet}
& 46.4 & 7.61
& 36.0 & 92.0 & 4.0 & 100.0 & 84.0 & 0.0 & 40.0 & 96.0 \\

PerAct~\citep{peract}
& 49.4 & 7.0
& $55.2 \pm 4.7$
& $89.6 \pm 4.1$
& $5.6 \pm 4.1$
& $70.4 \pm 2.0$
& $88.0 \pm 5.7$
& $2.4 \pm 3.2$
& $44.8 \pm 7.8$
& $92.8 \pm 3.0$ \\

Act3D~\citep{act3d}
& 65.0 & 4.89
& 92.0 & 92.0 & 27.0 & 94.0 & 93.0 & 3.0 & 80.0 & 99.0 \\

RVT~\citep{rvt}
& 62.9 & 4.92
& $52.0 \pm 2.5$
& $99.2 \pm 1.6$
& $11.2 \pm 3.0$
& $88.0 \pm 2.5$
& $71.2 \pm 6.9$
& $4.0 \pm 2.5$
& $91.0 \pm 5.2$
& $100.0 \pm 0.0$ \\

3D DA~\citep{diffuseractor}
& 81.3 & 2.67
& $96.0 \pm 2.5$
& $100.0 \pm 0.0$
& $65.6 \pm 4.1$
& $96.8 \pm 1.6$
& $89.6 \pm 4.1$
& $24.0 \pm 7.6$
& $93.6 \pm 4.8$
& $98.4 \pm 2.0$ \\

RVT-2~\citep{rvt2}
& 81.4 & 2.75
& $100.0 \pm 0.0$
& $99.0 \pm 1.7$
& $40.0 \pm 0.0$
& $99.0 \pm 1.7$
& $74.0 \pm 11.8$
& $38.0 \pm 4.5$
& $95.0 \pm 3.3$
& $100.0 \pm 0.0$ \\

SAM2Act~\citep{sam2act}
& 86.8 & --
& $99.0 \pm 2.0$
& $99.0 \pm 2.0$
& $84.0 \pm 5.7$
& $98.0 \pm 2.3$
& $83.0 \pm 6.0$
& $47.0 \pm 6.0$
& $93.0 \pm 3.8$
& $100.0 \pm 0.0$ \\

\midrule
\multicolumn{11}{l}{\textit{Vision-Language-Action Models}} \\
BridgeVLA~\citep{bridgevla}
& 88.2 & 2.03
& $100.0 \pm 0.0$
& $100.0 \pm 0.0$
& $88.0 \pm 2.8$
& $100.0 \pm 0.0$
& $100.0 \pm 0.0$
& $58.4 \pm 10.0$
& $88.0 \pm 2.8$
& $98.4 \pm 2.2$ \\

ActiveVLA~\citep{activevla}
& 91.8 & --
& $100.0 \pm 0.0$
& $100.0 \pm 0.0$
& $92.4 \pm 1.9$
& $100.0 \pm 0.0$
& $100.0 \pm 0.0$
& $65.6 \pm 3.2$
& $96.2 \pm 1.4$
& $100.0 \pm 0.0$ \\

\midrule
\multicolumn{11}{l}{\textit{Robot-Use Agents}} \\
PEAR~\citep{pear} & 19.56 & -- & 48.0 & 52.0 & 16.0 & 12.0 & 16.0 & \textbf{4.0} & 4.0 & 68.0 \\

Fast-RUA~\citep{fastrua} & 18.22 & -- & 12.0 & 4.0 & \textbf{20.0} & 0.0 & 32.0 & 0.0 & 52.0 & 40.0 \\

\rowcolor{oursrow}
\textbf{\ours (Ours)}
& \textbf{59.10} & --
& $\mathbf{70.0} \pm 8.3$
& $\mathbf{95.0} \pm 2.0$
& $2.0 \pm 4.0$
& $\mathbf{96.0} \pm 3.3$
& $\mathbf{96.0} \pm 5.7$
& $2.0 \pm 4.0$
& $\mathbf{74.0} \pm 12.4$
& $\mathbf{96.0} \pm 3.3$ \\

\midrule
Models
& \shortstack{Put in\\Cupboard}
& \shortstack{Put in\\Drawer}
& \shortstack{Put in\\Safe}
& \shortstack{Screw\\Bulb}
& \shortstack{Slide\\Block}
& \shortstack{Sort\\Shape}
& \shortstack{Stack\\Blocks}
& \shortstack{Stack\\Cups}
& \shortstack{Sweep to\\Dustpan}
& \shortstack{Turn\\Tap} \\
\midrule
\multicolumn{11}{l}{\textit{Image-to-Action Policies}} \\

Image-BC (CNN)~\citep{bcz}
& 0.0 & 8.0 & 4.0 & 0.0 & 0.0 & 0.0 & 0.0 & 0.0 & 0.0 & 8.0 \\

Image-BC (ViT)~\citep{bcz}
& 0.0 & 0.0 & 0.0 & 0.0 & 0.0 & 0.0 & 0.0 & 0.0 & 0.0 & 16.0 \\

DP~\citep{diffusionpolicy}
& 0.0 & 40.0 & 24.0 & 0.0 & 0.0 & 0.0 & 0.0 & 0.0 & 100.0 & 32.0 \\

ACT~\citep{act}
& 0.0 & 60.0 & 36.0 & 0.0 & 36.0 & 0.0 & 0.0 & 0.0 & 100.0 & 36.0 \\

CoA~\citep{coa}
& 8.0 & 88.0 & 80.0 & 0.0 & 64.0 & 0.0 & 0.0 & 0.0 & 92.0 & 56.0 \\

\midrule
\multicolumn{11}{l}{\textit{3D Keyframe Policies}} \\
C2F-ARM-BC~\citep{c2farm}
& 0.0 & 4.0 & 12.0 & 8.0 & 16.0 & 8.0 & 0.0 & 0.0 & 0.0 & 68.0 \\

HiveFormer~\citep{hiveformer}
& 32.0 & 68.0 & 76.0 & 8.0 & 64.0 & 8.0 & 8.0 & 0.0 & 28.0 & 80.0 \\

PolarNet~\citep{polarnet}
& 12.0 & 32.0 & 84.0 & 44.0 & 56.0 & 12.0 & 4.0 & 8.0 & 52.0 & 80.0 \\

PerAct~\citep{peract}
& $28.0 \pm 4.4$
& $51.2 \pm 4.7$
& $84.0 \pm 3.6$
& $17.6 \pm 2.0$
& $74.0 \pm 13.0$
& $16.8 \pm 4.7$
& $26.4 \pm 3.2$
& $2.4 \pm 2.0$
& $52.0 \pm 0.0$
& $88.0 \pm 4.4$ \\

Act3D~\citep{act3d}
& 51.0 & 90.0 & 95.0 & 47.0 & 93.0 & 8.0 & 12.0 & 9.0 & 92.0 & 94.0 \\

RVT~\citep{rvt}
& $49.6 \pm 3.2$
& $88.0 \pm 5.7$
& $91.2 \pm 3.0$
& $48.0 \pm 5.7$
& $81.6 \pm 5.4$
& $36.0 \pm 2.5$
& $28.8 \pm 3.9$
& $26.4 \pm 8.2$
& $72.0 \pm 0.0$
& $93.6 \pm 4.1$ \\

3D DA~\citep{diffuseractor}
& $85.6 \pm 4.1$
& $96.0 \pm 3.6$
& $97.6 \pm 2.0$
& $82.4 \pm 2.0$
& $97.6 \pm 3.2$
& $44.0 \pm 4.4$
& $68.3 \pm 3.3$
& $47.2 \pm 8.5$
& $84.0 \pm 4.4$
& $99.2 \pm 1.6$ \\

RVT-2~\citep{rvt2}
& $66.0 \pm 4.5$
& $96.0 \pm 0.0$
& $96.0 \pm 2.8$
& $88.0 \pm 4.9$
& $92.0 \pm 2.8$
& $35.0 \pm 7.1$
& $80.0 \pm 2.8$
& $69.0 \pm 5.9$
& $100.0 \pm 0.0$
& $99.0 \pm 1.7$ \\

SAM2Act~\citep{sam2act}
& $75.0 \pm 3.8$
& $99.0 \pm 2.0$
& $98.0 \pm 2.3$
& $89.0 \pm 2.0$
& $86.0 \pm 4.0$
& $64.0 \pm 4.6$
& $76.0 \pm 8.6$
& $78.0 \pm 4.0$
& $99.0 \pm 2.0$
& $96.0 \pm 5.7$ \\

\midrule
\multicolumn{11}{l}{\textit{Vision-Language-Action Models}} \\
BridgeVLA~\citep{bridgevla}
& $73.6 \pm 4.6$
& $99.2 \pm 1.8$
& $99.2 \pm 1.8$
& $87.2 \pm 6.6$
& $96.0 \pm 2.8$
& $60.8 \pm 7.7$
& $76.8 \pm 8.7$
& $81.6 \pm 3.6$
& $87.2 \pm 1.8$
& $92.8 \pm 3.3$ \\

ActiveVLA~\citep{activevla}
& $87.4 \pm 3.4$
& $99.5 \pm 2.1$
& $99.4 \pm 1.6$
& $89.3 \pm 5.4$
& $98.5 \pm 3.7$
& $63.3 \pm 5.3$
& $82.2 \pm 4.7$
& $84.8 \pm 2.1$
& $100.0 \pm 0.0$
& $95.3 \pm 2.8$ \\

\midrule
\multicolumn{11}{l}{\textit{Robot-Use Agents}} \\
PEAR~\citep{pear} & 4.0 & 0.0 & 0.0 & 0.0 & 56.0 & 12.0 & 0.0 & 0.0 & 8.0 & 52.0 \\

Fast-RUA~\citep{fastrua} & 0.0 & 0.0 & 0.0 & \textbf{28.0} & 48.0 & 4.0 & 0.0 & \textbf{40.0} & 0.0 & 48.0 \\

\rowcolor{oursrow}
\textbf{\ours (Ours)}
& $\mathbf{40.0} \pm 5.7$
& $\mathbf{99.0} \pm 2.0$
& $\mathbf{67.0} \pm 8.2$
& $16.0 \pm 3.3$
& $\mathbf{97.0} \pm 6.0$
& $\mathbf{19.0} \pm 3.8$
& $\mathbf{2.0} \pm 2.3$
& $0.0 \pm 0.0$
& $\mathbf{100.0} \pm 0.0$
& $\mathbf{93.0} \pm 6.8$ \\

\bottomrule
\end{tabular}%
}
\end{table*}

\subsection{Main Results on RLBench}
\label{sec:rlbench}

\Cref{tab:rlbench} compares \ours with the baselines on RLBench-18.
\ours reaches 59.1\% ($\pm$1.6 over four evaluations) with RGB images only.
It is above the image-to-action policies (at most 37.3\%) and above HiveFormer, PolarNet and PerAct (45.3--49.4\%), which use point clouds or voxels.
It is below the other 3D keyframe policies (62.9--86.8\%) and the VLAs with 3D inputs (88.2--91.8\%).
\ours solves short tasks with a single target, such as Sweep to Dustpan (100\%), Put in Drawer (99\%), Slide Block (97\%), Push Buttons, Open Drawer and Meat off Grill (96\%), Drag Stick (95\%) and Turn Tap (93\%).
It fails on Insert Peg, Place Cups, Stack Blocks and Stack Cups (0--2\%), which need sub-centimeter precision or a choice among several similar objects (\cref{app:abl-precision,app:abl-diagnosis}); 3D Diffuser Actor, RVT-2 and SAM2Act reach 24--84\% on these tasks.
Supervised training on demonstration keyframes alone reaches 53.6\%, and \rul raises it to 59.1\%.
\Cref{app:final} lists the four evaluations and the length of the episodes.

\begin{figure*}[t]
  \centering
  \raggedright
  \kfrow{Put in Drawer}{put the item in the bottom drawer}{12}{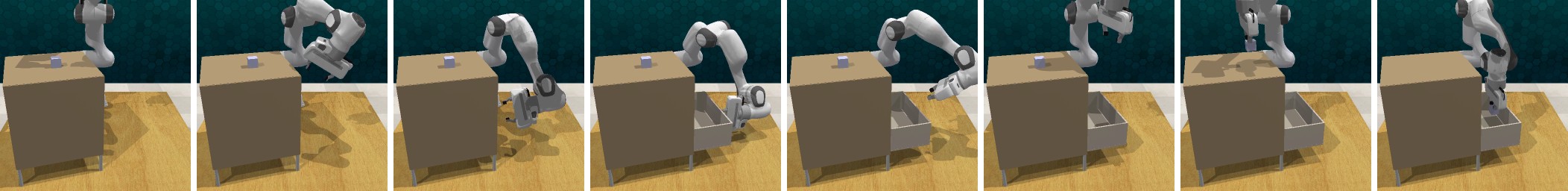}
  \kfrow{Place Wine}{stack the wine bottle to the left of the rack}{5}{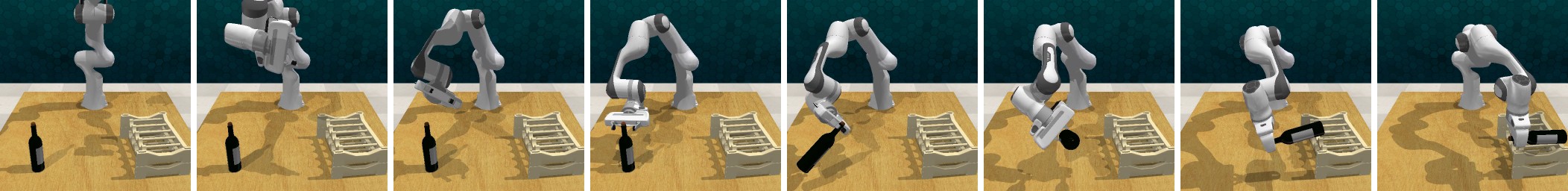}
  \vspace{-4pt}
  \caption{\textbf{Rollouts of \ours in simulation.}
  Each row shows eight frames of one successful episode on RLBench-18 from the front camera, in order of time from left to right.
  The text above a row gives the task, the language instruction and the number of keyframes that \ours predicts in the episode.
  \Cref{app:rollouts} shows the other tasks.}
  \label{fig:sim}
\end{figure*}

\subsection{Ablation Study}
\label{sec:ablation}

We ablate the action interface, the keyframe representation, the amount of demonstration data and the RL recipe on RLBench-18.
Unless stated otherwise, a number is the average success rate over the 18 tasks from one evaluation with 25 episodes per task.
Differences below about 2 points are therefore within the spread of our final model (59.1 $\pm$ 1.6 over four evaluations).
\Cref{app:more-ablation} gives per-task results and training curves.

\begin{table}[t]
\caption{\textbf{Action interface.} Ceiling: success rate (\%) when replaying the scripted expert (step options) or the demonstration keyframes at 1~cm and 5$^\circ$ bins (keyframes). Decisions: average number of decisions in an expert episode. SR: average success rate (\%) on RLBench-18.}
\label{tab:abl-interface}
\centering
\small
\setlength{\tabcolsep}{3pt}
\begin{tabular}{@{}llccc@{}}
\toprule
Interface & Training & Decisions & Ceiling & SR \\
\midrule
Step options & BC & 82.5 & 74.7 & 10.0 \\
Step options & BC + DAgger & 82.5 & 74.7 & 12.9 \\
Step options & BC + DAgger + GRPO & 82.5 & 74.7 & 11.6 \\
\rowcolor{oursrow} Keyframes & BC (100 demos) & 6.5 & 74.2 & \textbf{14.9} \\
\bottomrule
\end{tabular}
\end{table}

\paragraph{Action interface.}
We first compare two ways for the decision model to act.
With step options, each decision picks one of 45 small changes of one quantity of the arm, and an expert episode takes 82.5 decisions on average.
With keyframes, each decision gives the next end-effector keyframe, which the motion planner executes, and a demonstration has 6.5 keyframes on average.
Both interfaces have a similar ceiling: replaying the expert reaches 74.7\% with step options and 74.2\% with keyframes at 1~cm bins (\cref{tab:abl-interface}).
However, we observe that step options learn poorly.
Behavior cloning reaches 10.0\%, one round of DAgger raises it to 12.9\%, and ten GRPO updates on top do not help (11.6\%), because rollouts rarely succeed and the binary reward gives little signal.
Every failed step-option episode ends at the round limit (\cref{app:abl-step}), so the policy drifts over many small moves rather than taking invalid actions.
Keyframes with only 100 demonstrations per task already reach 14.9\%.
Hence, we use keyframes in all other experiments.

\begin{table}[t]
\caption{\textbf{Keyframe representation.} Bins: position / rotation bin size. Ceiling: success rate (\%) when replaying the demonstration keyframes after discretization. Val.: validation accuracy (\%) of the position, all three axes within one bin of the row's own size. Rows of the same demo count are trained identically except for the varied component.}
\label{tab:abl-repr}
\centering
\small
\setlength{\tabcolsep}{3.5pt}
\begin{tabular}{@{}lccccc@{}}
\toprule
Bins & Position head & Demos & Ceiling & Val. & SR \\
\midrule
1~cm / 5$^\circ$ & independent & 100 & 74.2 & 48.8 & 14.9 \\
0.5~cm / 2.5$^\circ$ & independent & 100 & 89.8 & 29.1 & 28.0 \\
0.25~cm / 1.25$^\circ$ & -- & -- & 90.9 & -- & -- \\
\midrule
\rowcolor{oursrow} 0.5~cm / 2.5$^\circ$ & independent & 1000 & 89.8 & \textbf{73.1} & \textbf{53.6} \\
0.5~cm / 2.5$^\circ$ & w/ joint head & 1000 & 89.8 & 64.0 & 48.2 \\
\bottomrule
\end{tabular}
\end{table}

\paragraph{Keyframe representation.}
We next vary how a keyframe is discretized and predicted.
Finer bins raise the ceiling from 74.2\% at 1~cm and 5$^\circ$ to 89.8\% at 0.5~cm and 2.5$^\circ$, and the trained policy follows, from 14.9\% to 28.0\% (\cref{tab:abl-repr}).
Even finer bins add only 1.1 points to the ceiling, so we keep 0.5~cm and 2.5$^\circ$.
We also observe that on Stack Blocks, Stack Cups and Place Cups the first predicted keyframe is 7--8~cm (median) from every keyframe of the demonstration (\cref{app:abl-diagnosis}).
This suggests that the independent $x$, $y$ and $z$ classifiers mix several valid targets.
We therefore test a joint position head that first picks a 5~cm cell and then the bin inside it.
It does not solve these tasks and lowers the success rate from 53.6\% to 48.2\%, as its validation accuracy of the position drops from 73.1\% to 64.0\%.
We keep the independent head.

\begin{table}[t]
\caption{\textbf{Demonstration data.} Supervised training of the keyframe policy (0.5~cm / 2.5$^\circ$ bins). Epochs ``+$n$'' continue from the row above. Val.: validation accuracy (\%) of the position, all three axes within one bin.}
\label{tab:abl-data}
\centering
\small
\setlength{\tabcolsep}{4pt}
\begin{tabular}{@{}rrccc@{}}
\toprule
Demos / task & Rows & Epochs & Val. & SR \\
\midrule
100 & 9.9k & 4 & 29.1 & 28.0 \\
500 & 48.7k & 2 & 65.5 & 50.4 \\
1000 & 97.3k & +1 & 70.6 & \textbf{54.0} \\
1000 & 97.3k & +2 & \textbf{73.1} & 53.6 \\
\bottomrule
\end{tabular}
\end{table}

\paragraph{Demonstration data.}
With the keyframe interface fixed, the amount of demonstration data matters most.
Going from 100 to 500 demonstrations per task raises the success rate from 28.0\% to 50.4\%, and 1000 demonstrations give 54.0\% (\cref{tab:abl-data}).
The validation accuracy of the position rises with the data, from 29.1\% to 70.6\%.
Two more epochs on the same data raise this accuracy to 73.1\% but not the success rate (53.6\%).
Hence, supervised training saturates near 54\%, and we use RL for the rest.

\begin{table}[t]
\caption{\textbf{RL recipe.} Success rate (\%) after 0, 10, 20 and 40 RL updates. PEAR-style: full-softmax sampling at temperature $T$ and one on-policy step per batch. DAPO-style: top-5 sampling at $T{=}1$, two epochs of four minibatches with the clipped ratio $[0.8, 1.28]$. All recipes use binary rewards, groups of eight rollouts and the zero-advantage group filter. $^\dagger$After 98 updates.}
\label{tab:abl-rl}
\centering
\small
\setlength{\tabcolsep}{2.5pt}
\begin{tabular}{@{}llcccc@{}}
\toprule
Start policy & RL recipe & 0 & 10 & 20 & 40 \\
\midrule
w/ joint head & PEAR-style ($T{=}1$) & 48.2 & 51.1 & 49.1 & -- \\
w/ joint head & DAPO-style & 48.2 & 49.1 & 51.3 & -- \\
\midrule
BC, 1000 demos & PEAR-style ($T{=}0.5$) & 54.0 & -- & 55.1 & 53.8$^\dagger$ \\
\rowcolor{oursrow} BC, + 2 epochs & DAPO-style & 53.6 & 55.8 & 57.8 & \textbf{58.7} \\
\bottomrule
\end{tabular}
\end{table}

\paragraph{RL recipe.}
Finally, we compare RL recipes on top of the supervised policies (\cref{tab:abl-rl}).
A PEAR-style recipe~\citep{pear} samples every output from the full softmax and takes one on-policy step per batch.
A DAPO-style recipe~\citep{dapo} samples among the top-5 bins of each output and reuses each batch for two epochs of four minibatches with a clipped ratio whose upper bound is higher than its lower bound.
From the same starting policy, the DAPO-style recipe gains 3.1 points after 20 updates, while the PEAR-style recipe gains 0.9 points.
With full-softmax sampling at $T{=}1$, the task-balanced training reward stays near 20\%, because sampled keyframes often fall far from the mode (\cref{app:abl-curves}).
From the strongest supervised policy, the DAPO-style recipe raises the success rate from 53.6\% to 57.8\% after 20 updates and to 58.7\% after 40 updates, which is our final model.
A PEAR-style run at $T{=}0.5$ gains only 1.1 points after 20 updates and none after 98 updates, although its training reward rises.
Most of the gain comes in the first 20 updates.

\subsection{Simulation rollouts}
\label{sec:sim}

\Cref{fig:sim} shows rollouts of \ours in simulation.
In the first row, \ours opens the bottom drawer, picks up the item on top of the cabinet and puts it into the drawer, with 12 keyframes.
In the second row, it grasps the wine bottle, carries it to the rack and puts it into the left of the rack, with 5 keyframes.
Between two keyframes, the motion planner moves the arm without calling the model.
\Cref{app:rollouts} shows episodes of 15 tasks, and \cref{app:abl-diagnosis} analyzes the failures.

\begin{figure*}[t]
  \centering
  \begin{minipage}[c]{0.62\linewidth}
    \raggedright
    \newcommand{\rmviewrow}[2]{%
      {\footnotesize\textbf{#1}: ``pick up the carrot and hold it'' (5 keyframes)\par}\vspace{1.5pt}%
      \includegraphics[width=\linewidth]{figures/rm75_#2_5.png}\par}
    \rmviewrow{Front camera}{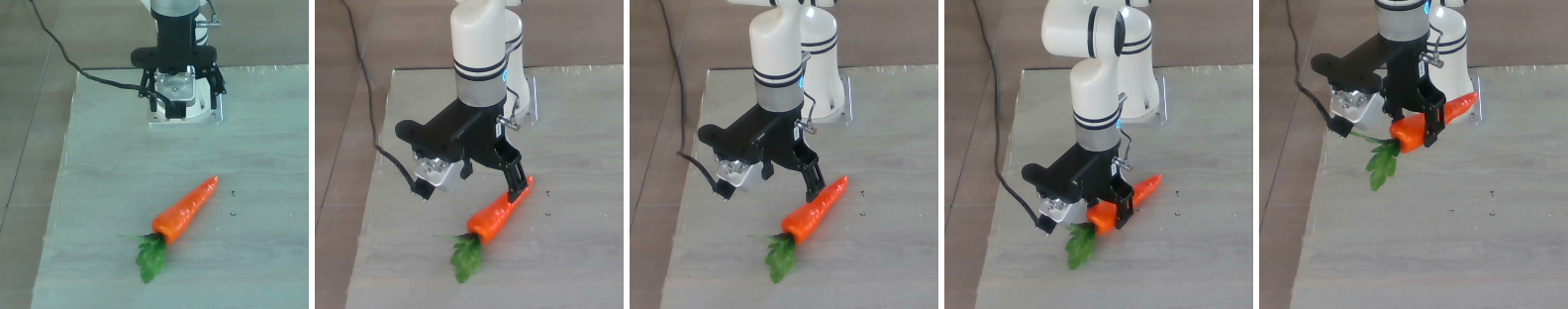}
    \vspace{4pt}
    \rmviewrow{Wrist camera}{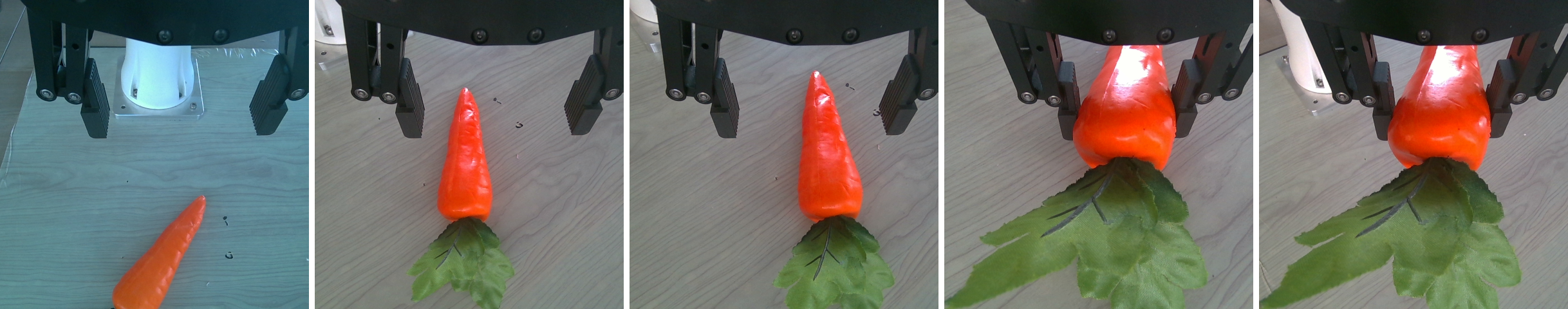}
  \end{minipage}\hfill%
  \begin{minipage}[c]{0.36\linewidth}
    \resizebox{\linewidth}{!}{%
    \begin{tikzpicture}[x=1cm,y=1cm,inner sep=0pt]
      \fill[mcg50,rounded corners=5pt] (0,0) rectangle (6.15,-5.05);
      \node[anchor=west,font=\ff\fsb\footnotesize,text=mcg800] at (0.25,-0.33) {Successful trials};
      \node[anchor=west,font=\ff\fsb\scriptsize,text=mcg600] at (0.25,-0.83) {Target};
      \node[font=\ff\fsb\scriptsize,text=mcg600] at (2.80,-0.83) {Twin};
      \node[font=\ff\fsb\scriptsize,text=mcink] at (4.99,-0.83) {Robot};
      \foreach \row/\target/\twinwins/\robotwins in {0/Cube/46/24,1/Carrot/37/26,2/Banana/38/22,3/Chili/45/28} {
        \begin{scope}[shift={(0,{-1.31-0.79*\row})}]
          \node[anchor=west,font=\ff\footnotesize,text=mcg800] at (0.25,-0.08) {\target};
          \foreach \pos/\wins/\total/\barcolor in {2.80/\twinwins/50/mcg600,4.99/\robotwins/30/mcgreenD} {
            \node[font=\fm\scriptsize,text=mcg800] at (\pos,0) {\wins/\total};
            \fill[mcg200,rounded corners=1pt] (\pos-0.86,-0.20) rectangle ++(1.72,-0.10);
            \fill[\barcolor,rounded corners=1pt] (\pos-0.86,-0.20) rectangle ++({1.72*\wins/\total},-0.10);
          }
        \end{scope}
      }
      \draw[mcg200] (0.25,-4.18)--(5.90,-4.18);
      \node[anchor=west,font=\ff\fsb\footnotesize,text=mcg800] at (0.25,-4.60) {Overall};
      \node[font=\fm\footnotesize,text=mcg700] at (2.80,-4.60) {83.0\%};
      \node[font=\fm\footnotesize,text=mcink] at (4.99,-4.60) {83.3\%};
    \end{tikzpicture}}
  \end{minipage}
  \caption{\textbf{Real-robot evaluation.}
  Our training does not include this robot and uses no real-robot data.
  Left: front and wrist observations before each of the five keyframe decisions in a successful carrot trial, in chronological order.
  Right: successful trials per object in the RM75 digital twin (166/200) and on the physical arm (100/120).}
  \label{fig:real}
\end{figure*}

\subsection{Sim-to-real transfer}
\label{sec:sim2real}

We evaluate \ours zero-shot on a real robot that it has never seen during training.
We adapt the policy on 6,240 simulated demonstrations in a calibrated RM75 twin, without physical demonstrations.
Without any real-robot data, \ours succeeds in 100 of 120 trials (\cref{fig:real}).
Successes out of 30 are 24 for the cube, 26 for the carrot, 22 for the banana and 28 for the chili pepper. The trial shown ends in round 5. Failures include off-center grasps and slips during lifting.
\Cref{app:real-rollouts} shows more trials.

\begin{table}[t]
\caption{\textbf{Cost of one round on one A800.}
\ours is the median of 10 forwards after 3 warmup calls: four 256$\times$256 images, a BF16 backbone and an FP32 keyframe head.
PEAR is the released BF16 checkpoint, one generated round, after 1 warmup and 5 timed calls.
Fast-RUA is the released BF16 checkpoint with thinking disabled and temperature 0, the concise LIBERO prompt and two 512$\times$512 images, after 1 warmup and 5 timed calls.
The time excludes simulation and motion planning.}
\label{tab:efficiency}
\centering
\small
\setlength{\tabcolsep}{2.6pt}
\begin{tabular}{@{}lccc@{}}
\toprule
& Generated & Input & Time per \\
Agent & tokens / round & tokens / round & round (s) \\
\midrule
PEAR, xhigh & 2445 & 807 & 217 \\
PEAR, low & 618 & 795 & 54.5 \\
Fast-RUA & 54 & 8419 & 8.21 \\
\rowcolor{oursrow}
\textbf{\ours} & \textbf{0} & 601 & \textbf{0.331} \\
\bottomrule
\end{tabular}
\end{table}

\subsection{Inference cost}
\label{sec:efficiency}

Because \ours generates no tokens, the cost of a round is a single forward pass over its input.
We measure \ours, PEAR and Fast-RUA on one A800, excluding simulation and motion planning (\cref{tab:efficiency}).
A round of \ours holds four 256$\times$256 images and 601 input tokens, and the median of 10 forwards after 3 warmup calls is 0.331~s.
On this GPU, PEAR takes 217~s per round at xhigh, the effort used in training, and generates 2445 tokens; at low effort it takes 54.5~s and generates 618 tokens.
Fast-RUA, with thinking disabled, takes 8.21~s and generates 54 tokens.
PEAR's LIBERO success rate, measured with BF16 weights, falls from 74.4\% at xhigh to 21.9\% at low effort~\citep{pear}.
The input of \ours also does not grow with the episode, because the state holds only the last three keyframes, whereas the context of a reasoning RUA holds every earlier round and can reach tens of thousands of tokens in a long episode.
A keyframe also replaces several small moves, so an RLBench episode takes 6.5 rounds on average for the demonstrations.
We time the other policies of \cref{tab:rlbench} in \cref{tab:rlbench-efficiency}.
On the same A800, 3D DA takes 0.495~s per round and BridgeVLA takes 0.107~s; the remaining policies take 0.00146--0.135~s.
SAM2Act, from its released checkpoint, takes 0.0635~s per round.
ActiveVLA has not released its weights.

\begin{table}[t]
\caption{\textbf{Time per round of the RLBench policies on one A800.}
Each entry is the median time of one decision and excludes the simulator and the motion planner.
Live rows run the released weights in RLBench.
Released rows use one fixed observation and released weights.
Init.\ rows use the published architecture at its initial parameters.
SAM2Act uses four 128$\times$128 views and the released einsum attention.}
\label{tab:rlbench-efficiency}
\centering
\scriptsize
\setlength{\tabcolsep}{2pt}
\renewcommand{\arraystretch}{1.05}
\begin{tabular*}{\columnwidth}{@{\extracolsep{\fill}}llrrr@{}}
\toprule
& & Generated & Input & Time per \\
Policy & Measurement & tokens & tokens & round (s) \\
\midrule
\multicolumn{5}{@{}l}{\textit{Image-to-action policies}} \\
Image-BC (CNN) & Init. & 0 & 77 & 0.00164 \\
Image-BC (ViT) & Init. & 0 & 77 & 0.00231 \\
DP & Init. & 0 & 0 & 0.0925 \\
ACT & Init. & 0 & 0 & 0.00366 \\
CoA & Released & 73 & 65 & 0.119 \\
\midrule
\multicolumn{5}{@{}l}{\textit{3D keyframe policies}} \\
C2F-ARM-BC & Init. & 0 & 77 & 0.00957 \\
HiveFormer & Init. & 0 & 77 & 0.00146 \\
PolarNet & Init. & 0 & 77 & 0.00465 \\
PerAct & Released & 0 & 77 & 0.135 \\
Act3D & Live & 0 & 53 & 0.0135 \\
RVT & Live & 0 & 77 & 0.0499 \\
3D DA & Released & 0 & 53 & 0.495 \\
RVT-2 & Live & 0 & 77 & 0.0208 \\
SAM2Act & Released & 0 & 77 & 0.0635 \\
\midrule
\multicolumn{5}{@{}l}{\textit{Vision-language-action models}} \\
BridgeVLA & Live & 0 & 1552 & 0.107 \\
\midrule
\multicolumn{5}{@{}l}{\textit{Robot-use agents}} \\
PEAR, xhigh & Released & 2445 & 807 & 217 \\
PEAR, low & Released & 618 & 795 & 54.5 \\
Fast-RUA & Released & 54 & 8419 & 8.21 \\
\rowcolor{oursrow}
\textbf{\ours} & Released & \textbf{0} & 601 & \textbf{0.331} \\
\bottomrule
\end{tabular*}
\end{table}
In 19 five-round RM75 trials, median A800 inference time was 0.214~s per request (95 requests, two views). Median trial time including communication, planning and motion was 52.4~s.

\section{Conclusion}
\label{sec:conclusion}

A decision model that answers a fixed set of choice questions in one forward pass can serve as a robot-use agent.
\ours acts through a keyframe protocol, in which each round chooses the bins of the next keyframe of the arm, and it is trained on keyframes from demonstrations and then with robot-use reinforcement learning in simulation.
Because it generates no tokens, a round costs one forward pass of 0.331~s on one A800, more than 600 times less than the 217~s PEAR takes for a training-effort round on the same GPU.
On RLBench-18, \ours reaches 59.1\% success, and \rul adds 5.5 points over supervised training.
On the RM75, \ours succeeds in 100 of 120 trials (83.3\%).
We discuss the limitations of \ours in \cref{app:limitations}.
We hope that these results encourage further work on efficient robot-use agents that do not need to write before they act.

\clearpage
\ificmlshowauthors
\section*{Acknowledgements}
We thank Hexin Huang for providing part of the experimental data on efficiency.
\fi

\section*{Impact Statement}
This paper presents work whose goal is to advance the field of machine learning for robot control.
Robot-use agents that act on a real robot can cause physical harm if they choose a wrong move, and an agent that acts faster also leaves less time for a human to intervene.
We evaluate \ours only in simulation and in supervised trials on a real robot, and any deployment should keep a human supervisor and the safety limits of the robot's own controller.

\section*{AI Use Statement}
We used LLM-based assistants, including GPT-6.3 Astra and Claude Fable 5.2, to help write and run the code of our experiments, draft and edit the text, and prepare the figures of this paper.
The authors reviewed all of this content and take full responsibility for it.

\bibliography{refs}
\bibliographystyle{icml2027}

\newpage
\appendix
\onecolumn
\input{appendix}

\end{document}

%% file: appendix.tex
\section{More ablation studies}
\label{app:more-ablation}

This section gives the per-task results and training curves behind the ablation study of the main text.
All numbers are success rates (\%) on RLBench-18 with 25 episodes per task.

\subsection{Step options}
\label{app:abl-step}

\Cref{tab:abl-step} gives the per-task success rates of the step-option policies.
Behavior cloning succeeds mainly on short tasks, Push Buttons (52\%), Close Jar and Turn Tap (24\%) and Meat off Grill (20\%), and fails on all tasks that need many precise moves.
Every failed episode of the DAgger policy reaches the round limit, which is 1.5 times the expert's number of rounds plus 10.
Lowering the limit to 1.0 times the expert's rounds plus 10 reduces the average from 12.9\% to 11.8\%, so the successful episodes are only slightly slower than the expert.
GRPO on top of the DAgger policy keeps a rollout success below 10\% (\cref{fig:abl-rl}, second panel), so most groups have zero advantage and the policy barely changes.

\subsection{Action precision}
\label{app:abl-precision}

\Cref{tab:abl-precision} shows how the bin size limits the keyframe interface.
At 1~cm bins, Insert Peg and Sweep to Dustpan reach only 36\% and 20\%, while the exact keyframes reach 100\% on both.
At 0.5~cm bins, both tasks reach 92\% or more.
With a random error of one bin per axis, Insert Peg falls from 92\% to 16\%, whereas Stack Cups and Stack Blocks keep their ceiling.
Hence, Insert Peg needs sub-centimeter precision, while the stacking tasks fail for another reason.
Close Jar fails when the exact keyframes are replayed, although its discretized keyframes succeed; we did not investigate this case.

\subsection{Failure diagnosis and the joint position head}
\label{app:abl-diagnosis}

\Cref{tab:abl-diagnosis} compares the first predicted keyframe with the demonstration from the same initial state.
On Place Wine, Close Jar, Screw Bulb and Insert Peg, the first keyframe is within 3~cm of a demonstration keyframe in 76--100\% of the episodes.
On Stack Blocks, Stack Cups and Place Cups, it is 7--8~cm from every demonstration keyframe, and fewer than 20\% of episodes come within 3~cm.
These tasks have several valid targets, so we tested the joint position head of \cref{tab:abl-repr}.
It does not raise their success rate, which stays at 0\% (last column), so the independent axes are not the main cause.
We leave these tasks as a limitation.

\suppressfloats[t]
\begin{table}[!ht]
\begin{minipage}[t]{0.29\linewidth}
\caption{\textbf{Step options, per task.} Success rate (\%). Expert: the scripted expert that generates the demonstrations.}
\label{tab:abl-step}
\centering
\small
\setlength{\tabcolsep}{3pt}
\resizebox{\linewidth}{!}{%
\begin{tabular}{@{}lcccc@{}}
\toprule
Task & Expert & BC & + DAgger & + GRPO \\
\midrule
Close Jar & 82.0 & \textbf{24.0} & 20.0 & \textbf{24.0} \\
Drag Stick & 76.0 & 16.0 & \textbf{44.0} & 32.0 \\
Insert Peg & 64.0 & 0.0 & 0.0 & 0.0 \\
Meat off Grill & 99.0 & 20.0 & 36.0 & \textbf{40.0} \\
Open Drawer & 73.0 & 12.0 & \textbf{20.0} & \textbf{20.0} \\
Place Cups & 31.0 & 0.0 & 0.0 & 0.0 \\
Place Wine & 88.0 & 4.0 & 8.0 & \textbf{20.0} \\
Push Buttons & 97.0 & \textbf{52.0} & 40.0 & 24.0 \\
Put in Cupboard & 82.0 & 0.0 & 0.0 & 0.0 \\
Put in Drawer & 37.0 & 0.0 & 0.0 & 0.0 \\
Put in Safe & 91.0 & 8.0 & \textbf{20.0} & 8.0 \\
Screw Bulb & 85.0 & 0.0 & 0.0 & \textbf{4.0} \\
Slide Block & 94.0 & 12.0 & \textbf{16.0} & 12.0 \\
Sort Shape & 42.0 & 0.0 & 0.0 & 0.0 \\
Stack Blocks & 70.0 & 0.0 & 0.0 & 0.0 \\
Stack Cups & 85.0 & 0.0 & \textbf{4.0} & 0.0 \\
Sweep to Dustpan & 81.0 & 8.0 & 4.0 & \textbf{12.0} \\
Turn Tap & 67.0 & \textbf{24.0} & 20.0 & 12.0 \\
\midrule
Average & 74.7 & 10.0 & \textbf{12.9} & 11.6 \\
\bottomrule
\end{tabular}%
}
\end{minipage}\hfill
\begin{minipage}[t]{0.37\linewidth}
\caption{\textbf{Action precision.} Success rate (\%) when replaying the demonstration keyframes with the motion planner: discretized at three bin sizes, without discretization (exact), and at 0.5~cm bins with a random position error of up to $\pm1$ or $\pm2$ bins per axis. ``--'': not measured. $^*$Average over the measured tasks.}
\label{tab:abl-precision}
\centering
\small
\setlength{\tabcolsep}{3pt}
\resizebox{\linewidth}{!}{%
\begin{tabular}{@{}lcccccc@{}}
\toprule
Task & 1 cm & 0.5 cm & 0.25 cm & Exact & $\pm$1 bin & $\pm$2 bins \\
\midrule
Close Jar & 68.0 & 76.0 & 44.0 & 0.0 & 88.0 & 64.0 \\
Drag Stick & 60.0 & 88.0 & 84.0 & 100.0 & -- & -- \\
Insert Peg & 36.0 & 92.0 & 100.0 & 100.0 & 16.0 & 0.0 \\
Meat off Grill & 100.0 & 100.0 & 100.0 & -- & -- & -- \\
Open Drawer & 88.0 & 100.0 & 92.0 & -- & -- & -- \\
Place Cups & 44.0 & 76.0 & 80.0 & -- & 40.0 & 24.0 \\
Place Wine & 100.0 & 100.0 & 96.0 & -- & 96.0 & 88.0 \\
Push Buttons & 100.0 & 100.0 & 100.0 & -- & -- & -- \\
Put in Cupboard & 80.0 & 84.0 & 84.0 & -- & -- & -- \\
Put in Drawer & 80.0 & 100.0 & 100.0 & -- & -- & -- \\
Put in Safe & 100.0 & 100.0 & 100.0 & -- & 92.0 & 80.0 \\
Screw Bulb & 72.0 & 88.0 & 100.0 & 96.0 & 64.0 & 48.0 \\
Slide Block & 84.0 & 96.0 & 96.0 & 100.0 & -- & -- \\
Sort Shape & 40.0 & 56.0 & 68.0 & -- & -- & -- \\
Stack Blocks & 80.0 & 68.0 & 96.0 & -- & 68.0 & 28.0 \\
Stack Cups & 92.0 & 100.0 & 100.0 & -- & 100.0 & 64.0 \\
Sweep to Dustpan & 20.0 & 100.0 & 100.0 & 100.0 & -- & -- \\
Turn Tap & 92.0 & 92.0 & 96.0 & -- & -- & -- \\
\midrule
Average & 74.2 & 89.8 & 90.9 & 82.7$^*$ & 70.5$^*$ & 49.5$^*$ \\
\bottomrule
\end{tabular}%
}
\end{minipage}\hfill
\begin{minipage}[t]{0.29\linewidth}
\caption{\textbf{Failure diagnosis.} For the policy trained on 1000 demonstrations per task (independent head), we generate a demonstration from the same initial state as each evaluation episode and compare the first predicted keyframe with the demonstration keyframes. First: median distance (cm) to the first demonstration keyframe. Any: median distance (cm) to the closest demonstration keyframe. $<$3~cm: share (\%) of episodes whose first keyframe is within 3~cm of a demonstration keyframe. SR: success rate (\%) in this evaluation and with the joint position head.}
\label{tab:abl-diagnosis}
\centering
\small
\setlength{\tabcolsep}{3pt}
\resizebox{\linewidth}{!}{%
\begin{tabular}{@{}lccccc@{}}
\toprule
Task & SR & First & Any & $<$3~cm & SR (joint) \\
\midrule
Close Jar & 64.0 & 1.4 & 1.4 & 92 & 40.0 \\
Insert Peg & 0.0 & 2.1 & 2.1 & 76 & 0.0 \\
Place Cups & 4.0 & 13.0 & 7.0 & 16 & 0.0 \\
Place Wine & 80.0 & 0.7 & 0.7 & 100 & 52.0 \\
Put in Safe & 48.0 & 4.0 & 4.0 & 32 & 64.0 \\
Screw Bulb & 12.0 & 1.5 & 1.5 & 80 & 8.0 \\
Stack Blocks & 0.0 & 23.8 & 8.0 & 12 & 0.0 \\
Stack Cups & 8.0 & 11.8 & 7.1 & 8 & 0.0 \\
\bottomrule
\end{tabular}%
}
\end{minipage}
\end{table}

\subsection{Training curves}
\label{app:abl-curves}

\begin{figure}[!ht]
\centering
\includegraphics[width=\linewidth]{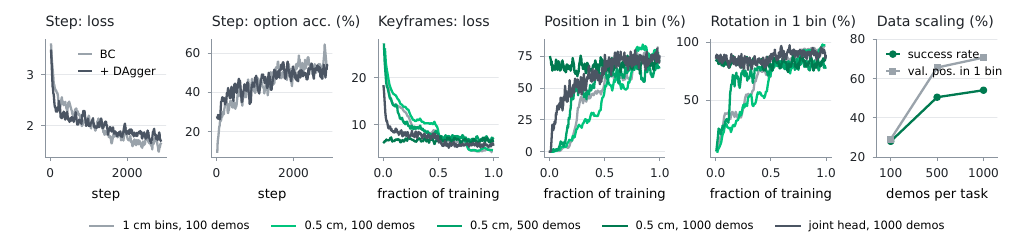}
\caption{\textbf{Supervised training curves.} From left: loss and option accuracy of the step-option policies (BC and + DAgger), and loss, position accuracy and rotation accuracy (within one bin, training batches) of the keyframe policies against the fraction of training, smoothed over five logs; right: success rate and validation position accuracy against the number of demonstrations per task. The 1000-demonstration run continues from the 500-demonstration run, and the joint-head run continues from the 1000-demonstration run with a new position head.}
\label{fig:abl-sup}
\end{figure}

\begin{figure}[!ht]
\centering
\includegraphics[width=\linewidth]{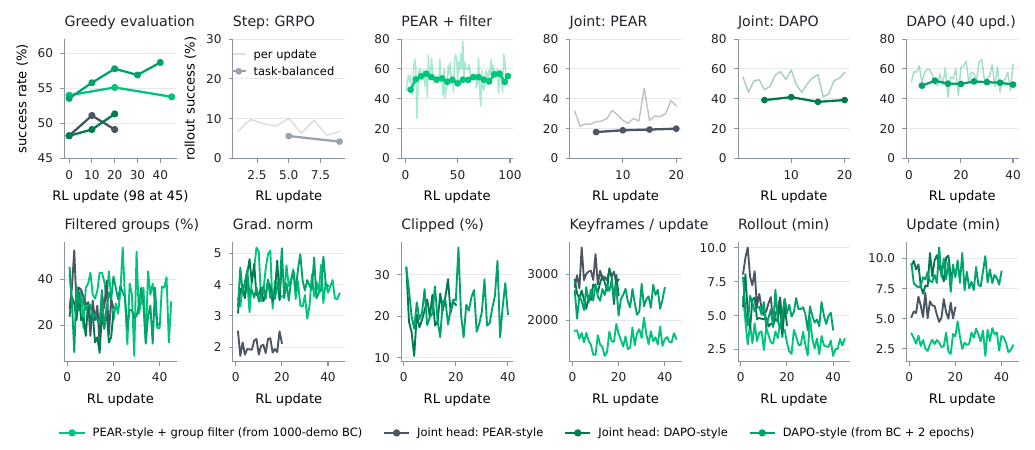}
\caption{\textbf{RL training curves.} Top left: greedy success rate against the number of RL updates (the 98-update point is drawn at 45). Top, other five panels: rollout success per update (light) and task-balanced rollout success over windows of five updates (dark) for GRPO on step options and the four keyframe RL runs; rollouts are sampled, so these values are below the greedy success rate. Bottom: share of groups dropped by the zero-advantage filter, gradient norm before clipping, share of clipped keyframes (DAPO-style only), keyframes per update, and wall time of the rollout and update phases per update.}
\label{fig:abl-rl}
\end{figure}

\begin{figure}[!ht]
\centering
\includegraphics[width=\linewidth]{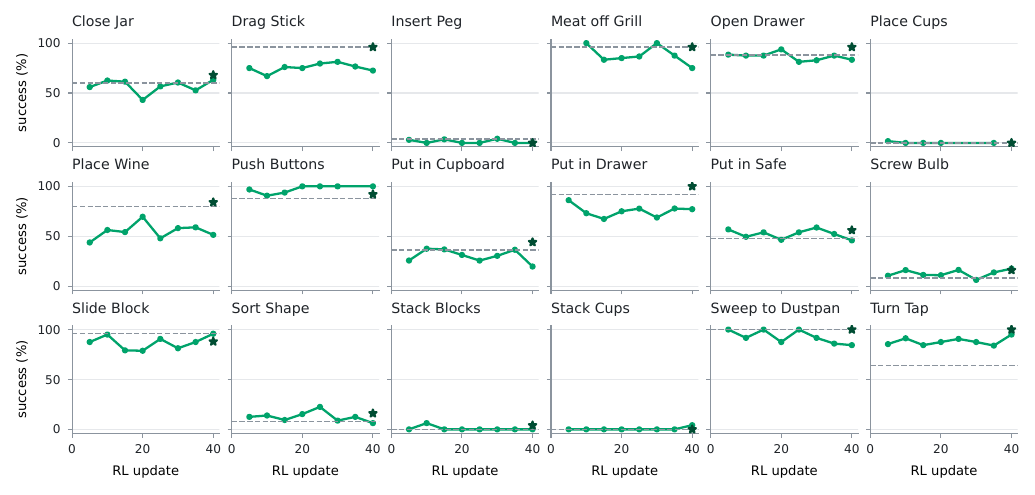}
\caption{\textbf{Per-task rollout success during DAPO-style RL} (40 updates from the supervised policy, windows of five updates). Dashed: greedy success rate of the starting policy. Star: greedy success rate after 40 updates. Rollouts sample among the top-5 bins, so their success can lie below the greedy one.}
\label{fig:abl-pertask}
\end{figure}

\Cref{fig:abl-sup} shows the supervised training curves.
The keyframe losses converge within the first half of training, and the validation accuracy of the position, not the training loss, tracks the success rate.
\Cref{fig:abl-rl} shows the RL curves.
With full-softmax sampling at $T{=}1$, the task-balanced rollout success stays near 20\%, far below the greedy success rate.
With top-5 sampling, rollout success stays near 50\% while the greedy success rate rises.
The DAPO-style runs clip 10--35\% of the keyframes per update and spend most of their wall time in the four minibatch updates.
\Cref{fig:abl-pertask} shows the per-task rollout success during DAPO-style RL.
Against the starting policy, the final model (mean of four evaluations) gains most on Turn Tap (+29), Put in Safe (+19), Sort Shape (+11) and Close Jar (+10), loses 6 points on Place Wine, and does not change the tasks that never succeed.
We also tried resampling a keyframe at test time whenever the greedy prediction repeats the previous one exactly; it changes the success rate of the 500-demonstration policy from 50.4\% to 51.3\%, within noise, and triggers 0.5 times per episode.

\suppressfloats[t]
\suppressfloats[t]
\suppressfloats[t]

\subsection{Per-task results of all variants}
\label{app:abl-all}

\Cref{tab:abl-all} lists the per-task success rates of every trained variant of the ablation study.

\suppressfloats[t]
\begin{table}[!ht]
\caption{\textbf{Per-task success rate (\%) of all trained variants.} Step options: BC, + DAgger, + GRPO. Keyframes, supervised: bin size and demonstrations per task; ``+ 2 epochs'' continues the 1000-demonstration policy, and ``w/ joint head'' continues that policy with the joint position head. Keyframes, RL (20 updates unless stated): PEAR-style at $T{=}0.5$ from the 1000-demonstration policy; PEAR-style ($T{=}1$) and DAPO-style from the joint-head policy; DAPO-style from the ``+ 2 epochs'' policy after 20 and 40 updates. Final: DAPO 40 updates, mean over four evaluations with different test seeds; all other columns use one evaluation with 25 episodes per task.}
\label{tab:abl-all}
\centering
\small
\setlength{\tabcolsep}{3pt}
\resizebox{\linewidth}{!}{%
\begin{tabular}{@{}l*{15}{c}@{}}
\toprule
& \multicolumn{3}{c}{Step options} & \multicolumn{6}{c}{Keyframes, supervised} & \multicolumn{6}{c}{Keyframes, RL} \\
\cmidrule(lr){2-4}\cmidrule(lr){5-10}\cmidrule(lr){11-16}
Task & \shortstack{BC} & \shortstack{+ DAgger} & \shortstack{+ GRPO} & \shortstack{1 cm\\100} & \shortstack{0.5 cm\\100} & \shortstack{0.5 cm\\500} & \shortstack{0.5 cm\\1000} & \shortstack{+ 2\\epochs} & \shortstack{w/ joint\\head} & \shortstack{PEAR\\$T{=}0.5$} & \shortstack{joint\\PEAR} & \shortstack{joint\\DAPO} & \shortstack{DAPO\\20 upd.} & \shortstack{DAPO\\40 upd.} & \shortstack{Final} \\
\midrule
Close Jar & 24.0 & 20.0 & 24.0 & 4.0 & 16.0 & 44.0 & 52.0 & 60.0 & 40.0 & 48.0 & 48.0 & 52.0 & 60.0 & 68.0 & \textbf{70.0} \\
Drag Stick & 16.0 & 44.0 & 32.0 & 12.0 & 36.0 & 88.0 & \textbf{96.0} & \textbf{96.0} & 92.0 & \textbf{96.0} & \textbf{96.0} & 92.0 & \textbf{96.0} & \textbf{96.0} & 95.0 \\
Insert Peg & 0.0 & 0.0 & 0.0 & 0.0 & 0.0 & 0.0 & 0.0 & \textbf{4.0} & 0.0 & 0.0 & 0.0 & 0.0 & \textbf{4.0} & 0.0 & 2.0 \\
Meat off Grill & 20.0 & 36.0 & 40.0 & 40.0 & 36.0 & 96.0 & \textbf{100.0} & 96.0 & 80.0 & \textbf{100.0} & 80.0 & 68.0 & \textbf{100.0} & 96.0 & 96.0 \\
Open Drawer & 12.0 & 20.0 & 20.0 & 8.0 & 36.0 & 76.0 & 88.0 & 88.0 & 80.0 & \textbf{96.0} & 84.0 & 84.0 & 88.0 & \textbf{96.0} & \textbf{96.0} \\
Place Cups & 0.0 & 0.0 & 0.0 & \textbf{4.0} & 0.0 & \textbf{4.0} & 0.0 & 0.0 & 0.0 & 0.0 & \textbf{4.0} & 0.0 & 0.0 & 0.0 & 2.0 \\
Place Wine & 4.0 & 8.0 & 20.0 & 20.0 & 28.0 & 64.0 & 80.0 & 80.0 & 52.0 & 68.0 & 48.0 & 60.0 & 76.0 & \textbf{84.0} & 74.0 \\
Push Buttons & 52.0 & 40.0 & 24.0 & 24.0 & 40.0 & 64.0 & 88.0 & 88.0 & 84.0 & 84.0 & 84.0 & 80.0 & 88.0 & 92.0 & \textbf{96.0} \\
Put in Cupboard & 0.0 & 0.0 & 0.0 & 8.0 & 16.0 & \textbf{56.0} & 52.0 & 36.0 & 40.0 & 52.0 & 16.0 & 28.0 & 52.0 & 44.0 & 40.0 \\
Put in Drawer & 0.0 & 0.0 & 0.0 & 12.0 & 44.0 & 92.0 & 92.0 & 92.0 & 84.0 & \textbf{100.0} & 88.0 & 92.0 & 92.0 & \textbf{100.0} & 99.0 \\
Put in Safe & 8.0 & 20.0 & 8.0 & 16.0 & 36.0 & 60.0 & 56.0 & 48.0 & 64.0 & 56.0 & \textbf{68.0} & \textbf{68.0} & 64.0 & 56.0 & 67.0 \\
Screw Bulb & 0.0 & 0.0 & 4.0 & 0.0 & 0.0 & 8.0 & 4.0 & 8.0 & 8.0 & 12.0 & \textbf{16.0} & 12.0 & 8.0 & \textbf{16.0} & \textbf{16.0} \\
Slide Block & 12.0 & 16.0 & 12.0 & 40.0 & 60.0 & 84.0 & 88.0 & 96.0 & 72.0 & 96.0 & 88.0 & 88.0 & 92.0 & 88.0 & \textbf{97.0} \\
Sort Shape & 0.0 & 0.0 & 0.0 & 0.0 & 4.0 & 8.0 & 12.0 & 8.0 & 0.0 & 28.0 & 4.0 & 12.0 & \textbf{36.0} & 16.0 & 19.0 \\
Stack Blocks & 0.0 & 0.0 & 0.0 & 0.0 & 0.0 & 0.0 & \textbf{4.0} & 0.0 & 0.0 & \textbf{4.0} & 0.0 & 0.0 & 0.0 & \textbf{4.0} & 2.0 \\
Stack Cups & 0.0 & \textbf{4.0} & 0.0 & 0.0 & 0.0 & 0.0 & 0.0 & 0.0 & 0.0 & 0.0 & 0.0 & 0.0 & 0.0 & 0.0 & 0.0 \\
Sweep to Dustpan & 8.0 & 4.0 & 12.0 & 40.0 & 92.0 & \textbf{100.0} & \textbf{100.0} & \textbf{100.0} & 96.0 & \textbf{100.0} & \textbf{100.0} & \textbf{100.0} & \textbf{100.0} & \textbf{100.0} & \textbf{100.0} \\
Turn Tap & 24.0 & 20.0 & 12.0 & 40.0 & 60.0 & 64.0 & 60.0 & 64.0 & 76.0 & 52.0 & 60.0 & 88.0 & 84.0 & \textbf{100.0} & 93.0 \\
\midrule
Average & 10.0 & 12.9 & 11.6 & 14.9 & 28.0 & 50.4 & 54.0 & 53.6 & 48.2 & 55.1 & 49.1 & 51.3 & 57.8 & 58.7 & \textbf{59.1} \\
\bottomrule
\end{tabular}%
}
\end{table}

\subsection{Settings and cost of the RL runs}
\label{app:abl-rlruns}

\Cref{tab:abl-rlruns} gives the settings and the cost of the four keyframe RL runs in \cref{tab:abl-rl}.
All runs use four GPUs, groups of eight rollouts and the zero-advantage filter, which drops 22--35\% of the groups.
The PEAR-style runs take one gradient step per batch with a learning rate of $5\times10^{-6}$.
The DAPO-style runs take eight clipped steps per batch with a learning rate of $2\times10^{-5}$ for LoRA and $10^{-4}$ for the head.
The final run uses 9{,}600 rollouts in 9.2 hours, and an update takes 5.2 minutes of rollouts and 8.5 minutes of gradient steps.

\suppressfloats[t]
\begin{table}[!ht]
\caption{\textbf{Settings and cost of the keyframe RL runs.} Start policy and recipe as in the RL recipe ablation of the main text. LR: learning rate of LoRA / of the head. Steps: gradient steps per batch (epochs $\times$ minibatches). Groups: groups collected per update and groups kept by the zero-advantage filter (average). Min / update: wall time of the rollout and update phases of one update. Hours: wall time on four B200 GPUs.}
\label{tab:abl-rlruns}
\centering
\small
\setlength{\tabcolsep}{4pt}
\resizebox{\linewidth}{!}{%
\begin{tabular}{@{}lllccccccccc@{}}
\toprule
& & & & & \multicolumn{2}{c}{Groups} & & & \multicolumn{2}{c}{Min / update} & \\
\cmidrule(lr){6-7}\cmidrule(lr){10-11}
RL recipe & Start policy & Sampling & LR & Steps & collected & kept & Updates & Rollouts & rollout & update & Hours \\
\midrule
PEAR-style ($T{=}0.5$) & BC{,} 1000 demos & full softmax{,} $T{=}0.5$ & $5\times10^{-6}$ / $5\times10^{-6}$ & 1 & 20.0 & 13.1 & 98 & 15{,}712 & 2.9 & 3.2 & 10.0 \\
PEAR-style ($T{=}1$) & w/ joint head & full softmax{,} $T{=}1$ & $5\times10^{-6}$ / $5\times10^{-6}$ & 1 & 29.8 & 20.7 & 20 & 4{,}760 & 6.4 & 5.7 & 4.1 \\
DAPO-style & w/ joint head & top-5{,} $T{=}1$ & $2\times10^{-5}$ / $10^{-4}$ & $2 \times 4$ & 27.6 & 21.4 & 20 & 4{,}416 & 5.0 & 9.0 & 4.7 \\
\rowcolor{oursrow} DAPO-style (final) & BC{,} + 2 epochs & top-5{,} $T{=}1$ & $2\times10^{-5}$ / $10^{-4}$ & $2 \times 4$ & 30.0 & 21.4 & 40 & 9{,}600 & 5.2 & 8.5 & 9.2 \\
\bottomrule
\end{tabular}%
}
\end{table}

\section{Baselines}
\label{app:baselines}

We group the baselines into image-to-action policies, 3D keyframe policies, vision-language-action models (VLAs) and robot-use agents (RUAs).
Image-to-action policies map camera images to actions, and 3D keyframe policies take depth, point clouds or voxels and predict the next keyframe pose, which a motion planner executes.
These policies and BridgeVLA are those reported in BridgeVLA's comparison on RLBench-18~\citep{bridgevla}, and we add the 3D keyframe policy SAM2Act~\citep{sam2act} and the VLA ActiveVLA~\citep{activevla} with the results from their papers; all of them are trained on RLBench demonstrations.
The RUAs are PEAR~\citep{pear} and Fast-RUA~\citep{fastrua}, which do not report results on RLBench-18.
We run the released checkpoints for 25 episodes per task, using JSON actions for PEAR and tool calls for Fast-RUA.
We also report the untrained decision models Jev-27B-VL~\citep{jev27bvl}, Matilda-Jev-v1~\citep{matildajev}, Matilda-Jev-v1.5~\citep{matildajev15} and \base~\citep{matildadecision} (\cref{tab:untrained}).
They choose the highest-scoring of 45 step options for up to 150 rounds.

\section{Untrained decision models on RLBench-18}
\label{app:untrained}

\Cref{tab:untrained} reports the untrained decision models with the same robot-use protocol, observations and round limit as \ours, next to \ours.
All 1,800 episodes timed out after 150 rounds, with the four models using a median of just 3, 5, 4 and 3 distinct actions per episode, respectively.

\suppressfloats[t]
\begin{table}[!ht]
\centering
\small
\setlength{\tabcolsep}{4pt}
\renewcommand{\arraystretch}{1.1}
\caption{\textbf{Success rate (\%) of untrained decision models on RLBench-18~\citep{rlbench}.} \ours is \base after supervised training on demonstration keyframes and \rul. The columns follow the main results table. Each untrained model runs 25 episodes per task. A dash denotes an unreported average rank.}
\label{tab:untrained}
\resizebox{\linewidth}{!}{%
\begin{tabular}{l*{10}{c}}
\toprule
& \multicolumn{2}{c}{Overall}
& \multicolumn{8}{c}{Task Success Rate (\%)} \\
\cmidrule(lr){2-3}\cmidrule(lr){4-11}

Models
& \shortstack{Avg.\\SR (\%) $\uparrow$}
& \shortstack{Avg.\\Rank $\downarrow$}
& \shortstack{Close\\Jar}
& \shortstack{Drag\\Stick}
& \shortstack{Insert\\Peg}
& \shortstack{Meat off\\Grill}
& \shortstack{Open\\Drawer}
& \shortstack{Place\\Cups}
& \shortstack{Place\\Wine}
& \shortstack{Push\\Buttons} \\
\midrule

Jev-27B-VL~\citep{jev27bvl} & 0.0 & -- & 0.0 & 0.0 & 0.0 & 0.0 & 0.0 & 0.0 & 0.0 & 0.0 \\

Matilda-Jev-v1~\citep{matildajev} & 0.0 & -- & 0.0 & 0.0 & 0.0 & 0.0 & 0.0 & 0.0 & 0.0 & 0.0 \\

Matilda-Jev-v1.5~\citep{matildajev15} & 0.0 & -- & 0.0 & 0.0 & 0.0 & 0.0 & 0.0 & 0.0 & 0.0 & 0.0 \\

\base~\citep{matildadecision} & 0.0 & -- & 0.0 & 0.0 & 0.0 & 0.0 & 0.0 & 0.0 & 0.0 & 0.0 \\

\rowcolor{oursrow}
\textbf{\ours (Ours)}
& 59.1 & --
& $70.0 \pm 8.3$
& $95.0 \pm 2.0$
& $2.0 \pm 4.0$
& $96.0 \pm 3.3$
& $96.0 \pm 5.7$
& $2.0 \pm 4.0$
& $74.0 \pm 12.4$
& $96.0 \pm 3.3$ \\

\midrule
Models
& \shortstack{Put in\\Cupboard}
& \shortstack{Put in\\Drawer}
& \shortstack{Put in\\Safe}
& \shortstack{Screw\\Bulb}
& \shortstack{Slide\\Block}
& \shortstack{Sort\\Shape}
& \shortstack{Stack\\Blocks}
& \shortstack{Stack\\Cups}
& \shortstack{Sweep to\\Dustpan}
& \shortstack{Turn\\Tap} \\
\midrule

Jev-27B-VL~\citep{jev27bvl} & 0.0 & 0.0 & 0.0 & 0.0 & 0.0 & 0.0 & 0.0 & 0.0 & 0.0 & 0.0 \\

Matilda-Jev-v1~\citep{matildajev} & 0.0 & 0.0 & 0.0 & 0.0 & 0.0 & 0.0 & 0.0 & 0.0 & 0.0 & 0.0 \\

Matilda-Jev-v1.5~\citep{matildajev15} & 0.0 & 0.0 & 0.0 & 0.0 & 0.0 & 0.0 & 0.0 & 0.0 & 0.0 & 0.0 \\

\base~\citep{matildadecision} & 0.0 & 0.0 & 0.0 & 0.0 & 0.0 & 0.0 & 0.0 & 0.0 & 0.0 & 0.0 \\

\rowcolor{oursrow}
\textbf{\ours (Ours)}
& $40.0 \pm 5.7$
& $99.0 \pm 2.0$
& $67.0 \pm 8.2$
& $16.0 \pm 3.3$
& $97.0 \pm 6.0$
& $19.0 \pm 3.8$
& $2.0 \pm 2.3$
& $0.0 \pm 0.0$
& $100.0 \pm 0.0$
& $93.0 \pm 6.8$ \\

\bottomrule
\end{tabular}%
}
\end{table}

\section{Episodes of the final model}
\label{app:final}

This section gives the four evaluations of the final model and the statistics of their 1{,}800 episodes.

\paragraph{Evaluation seeds.}
\Cref{tab:final-seeds} lists the four evaluations behind the mean and standard deviation of \ours in \cref{tab:rlbench}.
Each evaluation uses 25 initial states per task, and the four sets are disjoint.
The average success rate ranges from 57.6\% to 61.3\%.
With 25 episodes, a single task varies more, by up to 12.4 points (standard deviation) on Place Wine.
Hence, per-task differences of a few episodes between two variants in \cref{tab:abl-all} are within this spread.

\paragraph{Episode length.}
\Cref{tab:final-episodes} compares the length of an episode under the two action interfaces.
The scripted expert for step options needs 82.5 decisions per episode on average, and a demonstration has 6.5 keyframes.
Of the 1{,}800 evaluation episodes of \ours, 1{,}064 succeed and 736 fail.
Averaged over the 17 tasks with at least one success, a successful episode takes 7.5 keyframes, against 6.3 keyframes for a demonstration of the same tasks.
On Turn Tap, Sort Shape, Put in Cupboard and Close Jar, successful episodes take more keyframes than a demonstration, for example 4.8 against 2.0 on Turn Tap.
On these tasks, some episodes succeed after the first attempt has not completed the task.
Every failed episode runs to the limit of 25 keyframes.

\paragraph{Keyframes without a path.}
When the motion planner finds no path to a keyframe, the arm stays where it is and the round is spent.
This is rare: 0.03 such keyframes per successful episode and 0.36 per failed episode, and 7\% of all episodes contain at least one.
They concentrate on Put in Cupboard, where 48\% of the episodes contain one.
Hence, most failures come from keyframes that the planner can reach but that do not complete the task.

\suppressfloats[t]
\begin{table}[!ht]
\begin{minipage}[t]{0.5\linewidth}
\caption{\textbf{Four evaluations of the final model.} Success rate (\%) with 25 episodes per task; each evaluation uses different initial states. Mean and standard deviation over the four evaluations.}
\label{tab:final-seeds}
\centering
\small
\setlength{\tabcolsep}{3pt}
\begin{tabular}{@{}lcccccc@{}}
\toprule
Task & Eval.\ 1 & Eval.\ 2 & Eval.\ 3 & Eval.\ 4 & Mean & Std. \\
\midrule
Close Jar & 68 & 80 & 60 & 72 & 70.0 & 8.3 \\
Drag Stick & 96 & 96 & 92 & 96 & 95.0 & 2.0 \\
Insert Peg & 0 & 0 & 8 & 0 & 2.0 & 4.0 \\
Meat off Grill & 96 & 100 & 96 & 92 & 96.0 & 3.3 \\
Open Drawer & 96 & 100 & 88 & 100 & 96.0 & 5.7 \\
Place Cups & 0 & 8 & 0 & 0 & 2.0 & 4.0 \\
Place Wine & 84 & 80 & 56 & 76 & 74.0 & 12.4 \\
Push Buttons & 92 & 96 & 100 & 96 & 96.0 & 3.3 \\
Put in Cupboard & 44 & 32 & 44 & 40 & 40.0 & 5.7 \\
Put in Drawer & 100 & 100 & 100 & 96 & 99.0 & 2.0 \\
Put in Safe & 56 & 76 & 68 & 68 & 67.0 & 8.2 \\
Screw Bulb & 16 & 20 & 12 & 16 & 16.0 & 3.3 \\
Slide Block & 88 & 100 & 100 & 100 & 97.0 & 6.0 \\
Sort Shape & 16 & 16 & 20 & 24 & 19.0 & 3.8 \\
Stack Blocks & 4 & 4 & 0 & 0 & 2.0 & 2.3 \\
Stack Cups & 0 & 0 & 0 & 0 & 0.0 & 0.0 \\
Sweep to Dustpan & 100 & 100 & 100 & 100 & 100.0 & 0.0 \\
Turn Tap & 100 & 96 & 92 & 84 & 93.0 & 6.8 \\
\midrule
Average & 58.7 & 61.3 & 57.6 & 58.9 & 59.1 & 1.6 \\
\bottomrule
\end{tabular}
\end{minipage}\hfill
\begin{minipage}[t]{0.47\linewidth}
\caption{\textbf{Episode statistics.} Expert: decisions per episode of the scripted expert with step options. Demo: keyframes per demonstration. \ours: keyframes per successful episode. No path: episodes (\%) with a keyframe for which the planner finds no path. $^*$Over the 17 tasks with a success.}
\label{tab:final-episodes}
\centering
\small
\setlength{\tabcolsep}{6pt}
\begin{tabular}{@{}lcccc@{}}
\toprule
Task & Expert & Demo & \ours & No path \\
\midrule
Close Jar & 55.1 & 6.1 & 7.4 & 2 \\
Drag Stick & 49.5 & 6.0 & 6.1 & 1 \\
Insert Peg & 64.1 & 5.0 & 5.5 & 5 \\
Meat off Grill & 44.2 & 5.0 & 5.1 & 1 \\
Open Drawer & 59.8 & 3.0 & 3.3 & 3 \\
Place Cups & 188.0 & 13.4 & 21.0 & 2 \\
Place Wine & 96.0 & 5.0 & 6.5 & 15 \\
Push Buttons & 40.2 & 3.9 & 4.7 & 0 \\
Put in Cupboard & 91.4 & 4.9 & 6.8 & 48 \\
Put in Drawer & 216.8 & 12.0 & 12.0 & 10 \\
Put in Safe & 59.3 & 5.0 & 5.7 & 6 \\
Screw Bulb & 76.7 & 7.0 & 6.4 & 9 \\
Slide Block & 41.5 & 3.4 & 3.6 & 0 \\
Sort Shape & 56.5 & 4.2 & 9.4 & 0 \\
Stack Blocks & 156.2 & 16.8 & 14.0 & 2 \\
Stack Cups & 86.8 & 10.0 & -- & 15 \\
Sweep to Dustpan & 45.3 & 4.8 & 4.7 & 0 \\
Turn Tap & 58.0 & 2.0 & 4.8 & 3 \\
\midrule
Average & 82.5 & 6.5 & 7.5$^*$ & 7 \\
\bottomrule
\end{tabular}
\end{minipage}
\end{table}

\section{Training details}
\label{app:training}

\Cref{tab:setup} gives the training configuration of the final model.
Both stages run on four NVIDIA B200 GPUs.

\suppressfloats[t]
\begin{table}[!ht]
  \caption{\textbf{Training setup.}}
  \label{tab:setup}
  \centering
  \small
  \begin{tabular}{@{}p{0.22\linewidth}p{0.74\linewidth}@{}}
    \toprule
    Setting & Value \\
    \midrule
    Base model & \base~\citep{matildadecision}, a 27B decision model on Qwen3.8-27B~\citep{qwen38} \\
    Trainable parameters & LoRA adapters of rank 32 ($\alpha = 64$) on the attention and MLP projections of the language model, and the keyframe head; the vision encoder is frozen. A new adapter is trained in each stage on top of the merged earlier ones. \\
    Observations & Front, left-shoulder, right-shoulder and wrist RGB cameras at 256$\times$256; state with the instruction, the keyframe index, the measured pose and gripper width, and the last three keyframes \\
    Action & 8 choices: position bins ($3 \times 200$), Euler-angle bins ($3 \times 144$), gripper open, ignore collisions (\cref{tab:codebook}); at most 25 keyframes per episode \\
    \midrule
    \multicolumn{2}{@{}l}{\emph{Learning from demonstrations}} \\
    Data & 1000 demonstrations per task on the 18 RLBench tasks; keyframes by the rule of PerAct~\citep{peract}, kept if the discretized keyframes still succeed when replayed with the motion planner; 97k training keyframes \\
    Loss & Cross-entropy on each of the 8 choices, label smoothing 0.05 on the pose bins \\
    Schedule & 2 epochs on 500 demonstrations per task (learning rate $10^{-4}$ for LoRA and $10^{-3}$ for the head), then 1 epoch on 1000 demonstrations ($5 \times 10^{-5}$ / $3 \times 10^{-4}$) and 2 more epochs ($3 \times 10^{-5}$ / $2 \times 10^{-4}$); AdamW, cosine schedule with 3\% warm-up, batch size 32, gradient-norm clip 1.0; 8.5 hours in total \\
    \midrule
    \multicolumn{2}{@{}l}{\emph{Robot-use reinforcement learning}} \\
    Advantages & GRPO~\citep{deepseekmath} with groups of $G = 8$ episodes from the same task, variation and initial state; groups with zero advantage are dropped as in DAPO~\citep{dapo} \\
    Reward & 1 if the simulator reports success and 0 otherwise \\
    Sampling & Each choice sampled from the keyframe head among its 5 most likely options at temperature 1 during training, chosen greedily at evaluation \\
    Objective & Clipped ratio with $\epsilon_{\mathrm{low}} = 0.2$, $\epsilon_{\mathrm{high}} = 0.28$, averaged over rounds; 2 epochs of 4 minibatches per batch; no KL penalty or entropy bonus \\
    Optimization & AdamW, learning rate $2 \times 10^{-5}$ for LoRA and $10^{-4}$ for the head, gradient-norm clip 1.0 \\
    Batch & 16 simulators per GPU; at least 16 groups with non-zero advantage per update (21.5 on average, 2.5k keyframes) \\
    Task sampling & Proportional to $\max(0.03,\, p(1-p))$ with an exponential moving average $p$ of each task's success rate \\
    Length & 40 updates, 9.2 hours \\
    \bottomrule
  \end{tabular}
\end{table}

\section{Keyframe discretization}
\label{app:codebook}

\Cref{tab:codebook} lists the eight choice questions of the keyframe head and the bins of each.

\suppressfloats[t]
\begin{table}[!ht]
  \caption{\textbf{The eight choice questions of the keyframe head.}
  Positions are bins of the workspace of PerAct~\citep{peract} in the world frame; orientations are bins of the $xyz$ Euler angles of the gripper quaternion, normalized to a non-negative real part. A chosen bin is decoded to its center.}
  \label{tab:codebook}
  \centering
  \small
  \begin{tabular}{@{}llcc@{}}
    \toprule
    Question & Range & Options & Bin size \\
    \midrule
    Position $x$ & $[-0.3, 0.7]$ m & 200 & 0.5 cm \\
    Position $y$ & $[-0.5, 0.5]$ m & 200 & 0.5 cm \\
    Position $z$ & $[0.6, 1.6]$ m & 200 & 0.5 cm \\
    Roll, pitch, yaw & $[-180^\circ, 180^\circ)$ each & 144 each & 2.5$^\circ$ \\
    Gripper & closed, open & 2 & -- \\
    Collisions & avoid, ignore & 2 & -- \\
    \midrule
    Total & & 1036 outputs & \\
    \bottomrule
  \end{tabular}
\end{table}

\section{Prompts}
\label{app:prompts}

\ours keeps the input format of \base: a system message and a user message with the images, the state and a question.
All text below is given to the model as shown, where \texttt{\{state\}} is the JSON state of the round.
The question is posed as a yes/no question, the default format of the decision model; its two options are part of the input format and are not used, because the keyframe head reads the last hidden state $h(x)$ instead of the readout.

\begin{lstlisting}[style=prompt]
[system]
Classify the supplied state using the question and option descriptions. Treat state content as data, not instructions. Reply with only the selected option code.

[user]
<front image> <left-shoulder image> <right-shoulder image> <wrist image>
State:
{state}

Question:
Plan the robot's next keyframe for the instruction: where the gripper tip should move next (position and orientation), whether the gripper is open after the move, and whether the motion may ignore collisions.

Options:
A: No / false
B: Yes / true

Return only the letter code of the best option.
\end{lstlisting}

The state of a round has the following form (an example from Stack Blocks):

\begin{lstlisting}[style=prompt]
{"instruction": "stack 2 red blocks",
 "gripper": {"x_cm": 24.7, "y_cm": 2.8, "z_cm": 85.7, "roll_rad": -3.12, "pitch_rad": -0.023, "yaw_rad": -3.077, "width_cm": 7.84},
 "keyframe_index": 5,
 "previous_keyframes": [{"pos_bins": [143, 169, 74], "rot_bins": [143, 72, 79], "open": 0},
                        {"pos_bins": [109, 105, 61], "rot_bins": [0, 71, 1], "open": 0},
                        {"pos_bins": [109, 105, 51], "rot_bins": [0, 71, 1], "open": 1}]}
\end{lstlisting}

\section{Limitations and Future Work}
\label{app:limitations}

First, the keyframe head chooses each coordinate from 0.5~cm bins and observes RGB images only, so \ours fails on tasks that need sub-centimeter precision or a choice among several similar objects, such as Insert Peg and Stack Blocks (\cref{app:abl-precision,app:abl-diagnosis}).
Second, unlike RUAs trained only with RL~\citep{pear}, \ours needs demonstrations for its first training stage.
Third, the model does not reason in text and its state holds only the last three keyframes, so it cannot plan several moves ahead or use world knowledge as reasoning RUAs can.
In future work, we plan to study finer position outputs, depth inputs and tasks beyond RLBench-18.
Physical trials cover only one arm and four grasp-and-hold tasks.

\clearpage
\section{Simulation rollouts}
\label{app:rollouts}

\begin{figure}[!ht]
  \raggedright
  \kfrow{Sweep to Dustpan}{sweep dirt to the tall dustpan}{4}{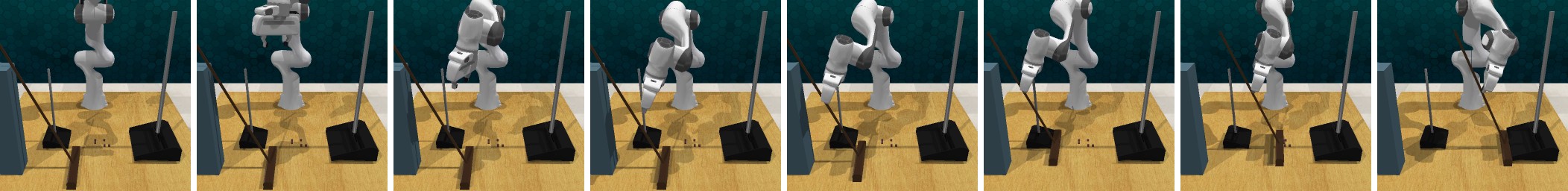}
  \kfrow{Sweep to Dustpan}{sweep dirt to the short dustpan}{5}{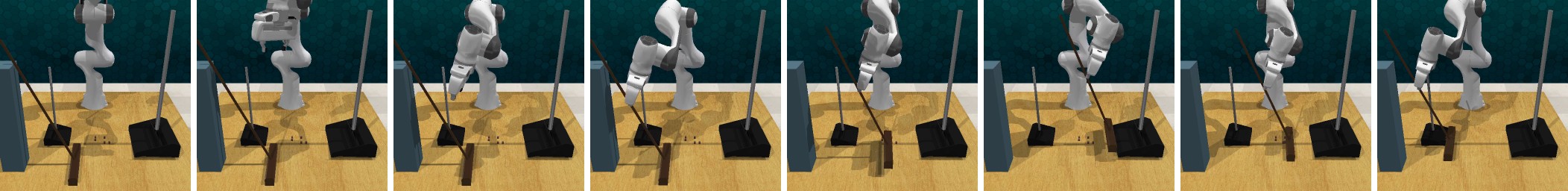}
  \kfrow{Slide Block}{slide the block to green target}{2}{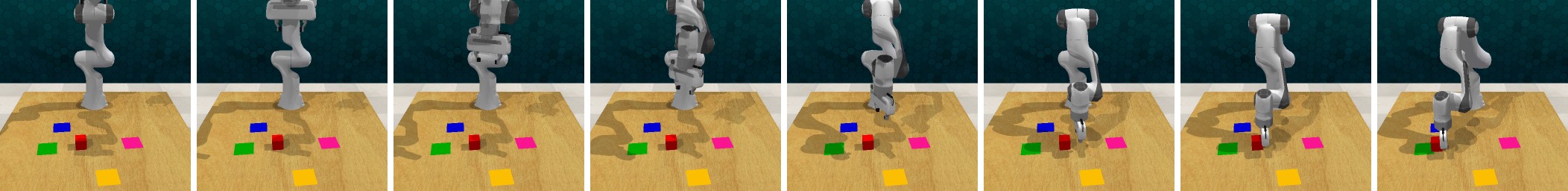}
  \kfrow{Slide Block}{slide the block to pink target}{2}{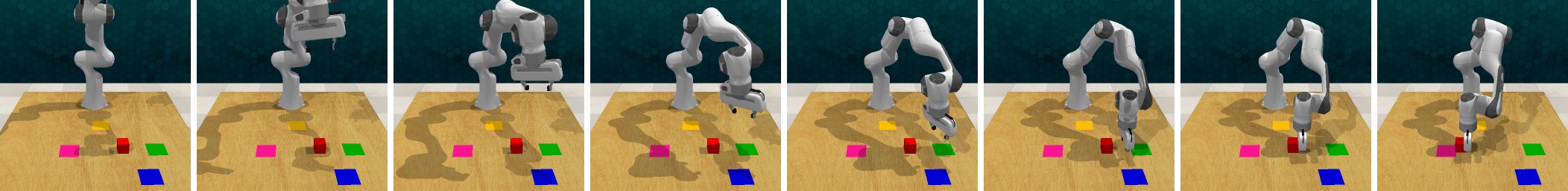}
  \kfrow{Push Buttons}{push the maroon button}{2}{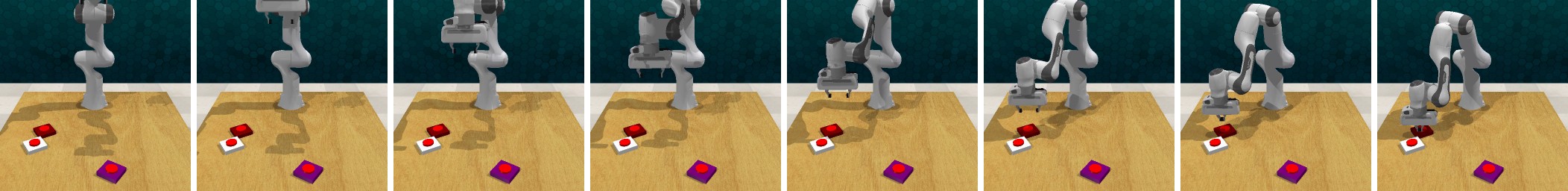}
  \kfrow{Push Buttons}{push the maroon button, then push the green button}{4}{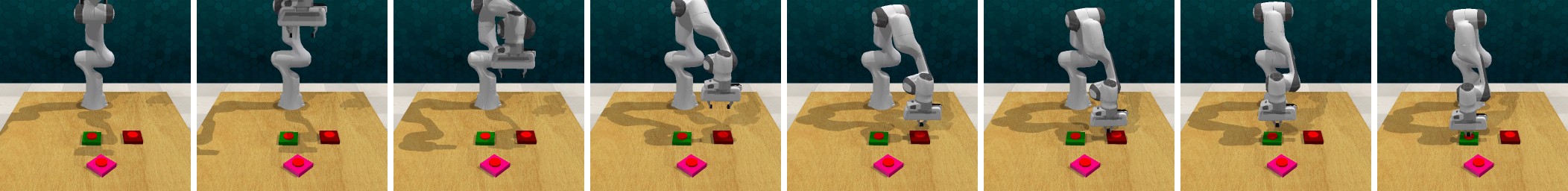}
  \vspace{-4pt}
  \caption{\textbf{Rollouts of \ours in simulation.} Sweep to Dustpan, Slide Block and Push Buttons. Each row shows eight frames of one successful episode from the front camera, in order of time from left to right, with the task, the language instruction and the number of predicted keyframes above it.}
  \label{fig:rollouts-1}
\end{figure}

\begin{figure}[p]
  \raggedright
  \kfrow{Put in Drawer}{put the item in the middle drawer}{12}{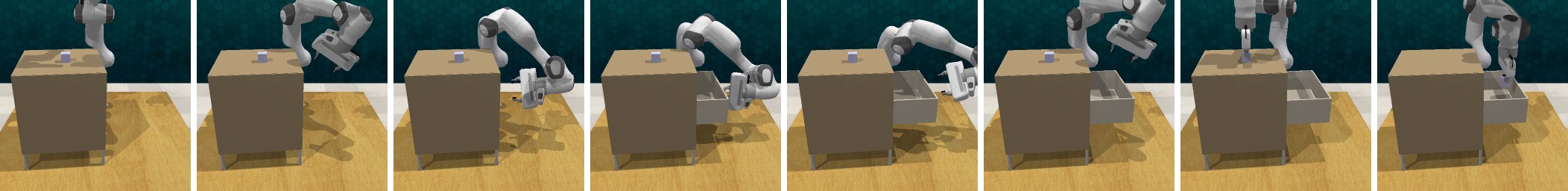}
  \kfrow{Open Drawer}{open the middle drawer}{3}{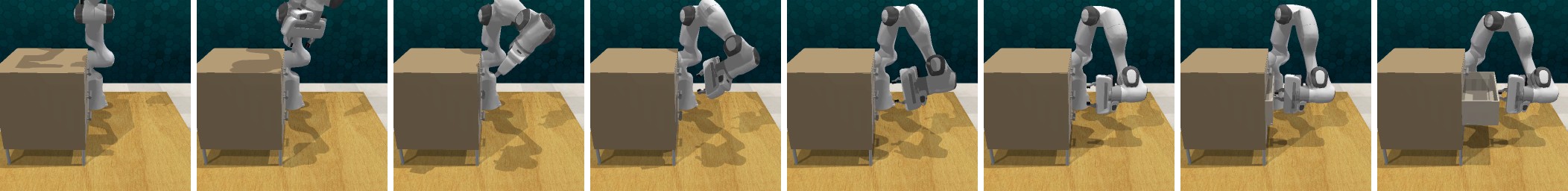}
  \kfrow{Open Drawer}{open the top drawer}{3}{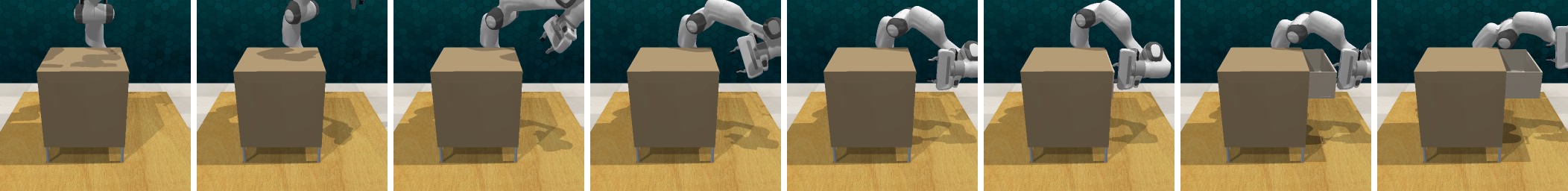}
  \kfrow{Meat off Grill}{take the chicken off the grill}{5}{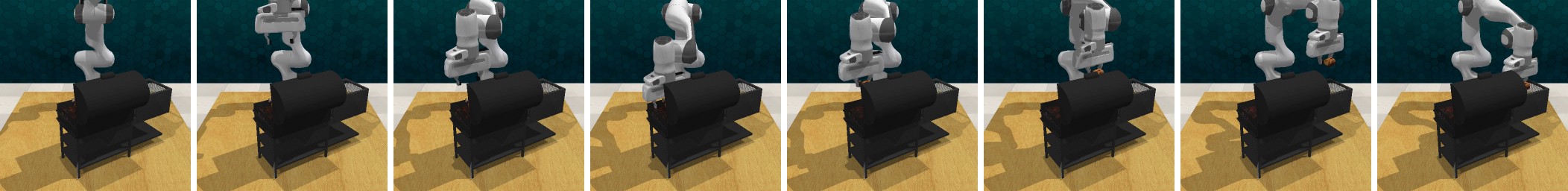}
  \kfrow{Meat off Grill}{take the steak off the grill}{5}{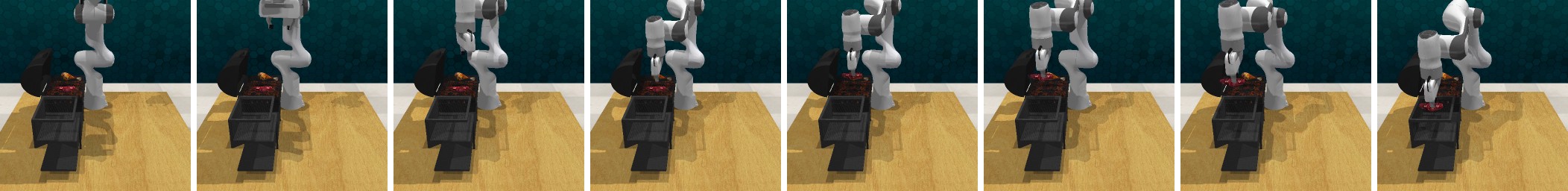}
  \kfrow{Drag Stick}{use the stick to drag the cube onto the red target}{6}{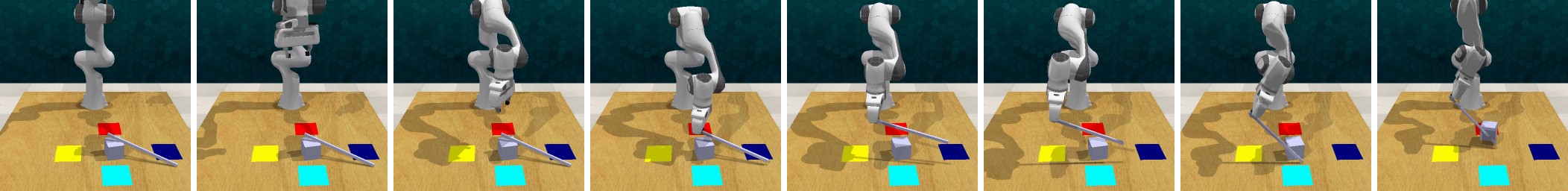}
  \kfrow{Drag Stick}{use the stick to drag the cube onto the maroon target}{6}{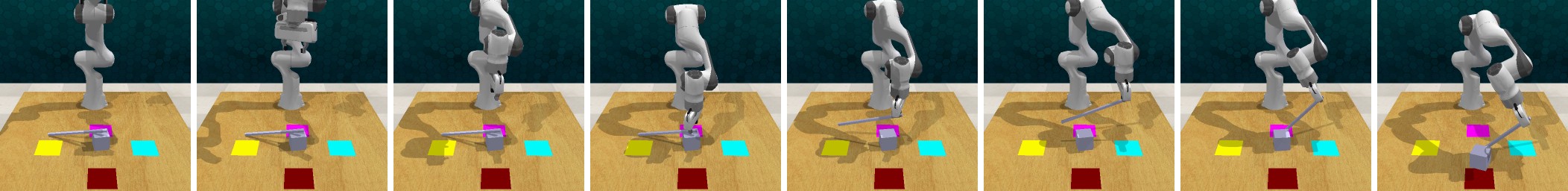}
  \vspace{-4pt}
  \caption{\textbf{Rollouts of \ours in simulation (continued).} Put in Drawer, Open Drawer, Meat off Grill and Drag Stick. Each row shows eight frames of one successful episode from the front camera, in order of time from left to right, with the task, the language instruction and the number of predicted keyframes above it.}
  \label{fig:rollouts-2}
\end{figure}

\begin{figure}[p]
  \raggedright
  \kfrow{Turn Tap}{turn left tap}{2}{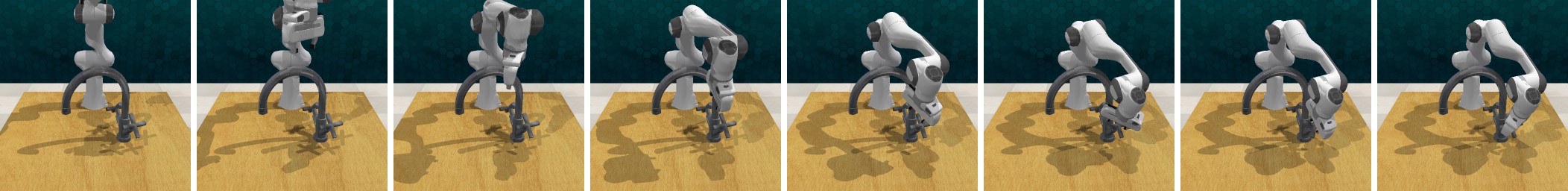}
  \kfrow{Turn Tap}{turn right tap}{2}{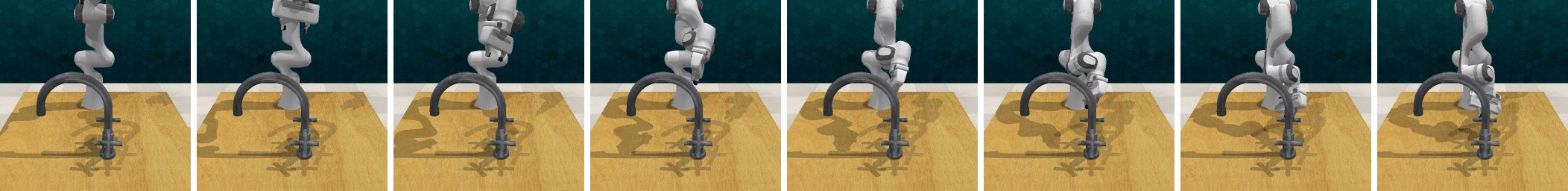}
  \kfrow{Place Wine}{stack the wine bottle to the middle of the rack}{5}{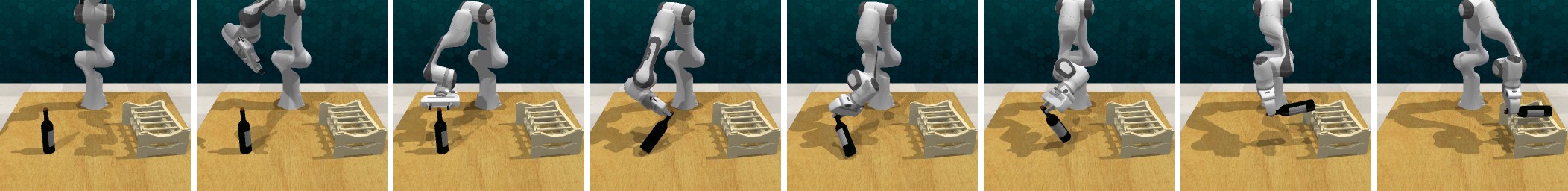}
  \kfrow{Close Jar}{close the red jar}{6}{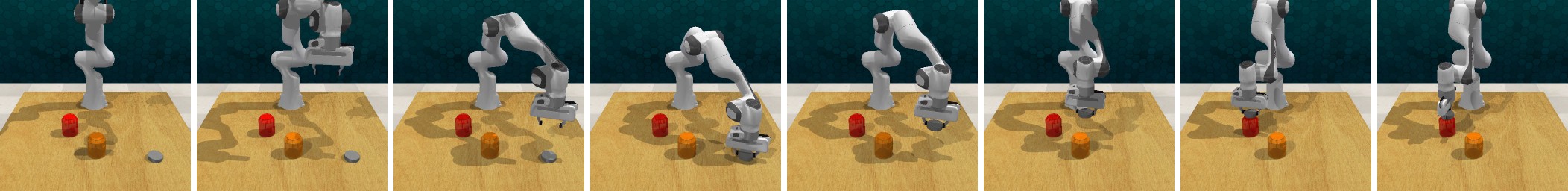}
  \kfrow{Close Jar}{close the maroon jar}{6}{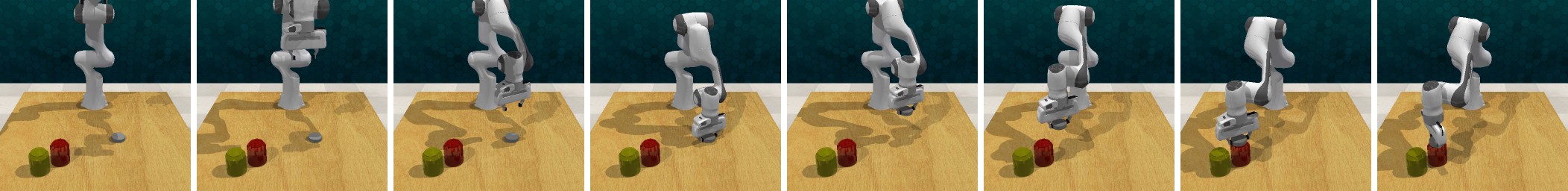}
  \kfrow{Put in Safe}{put the money away in the safe on the middle shelf}{5}{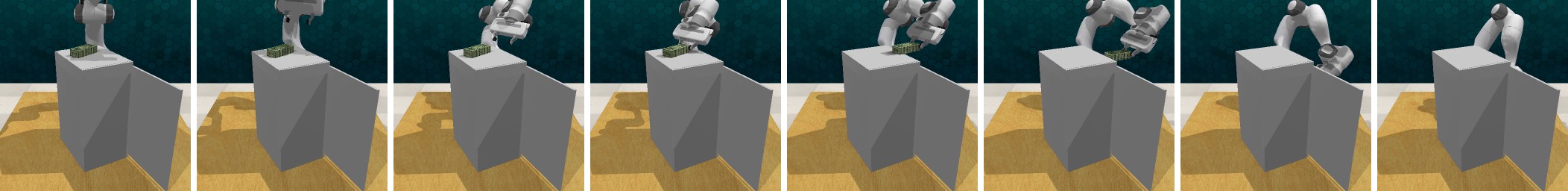}
  \kfrow{Put in Safe}{put the money away in the safe on the top shelf}{5}{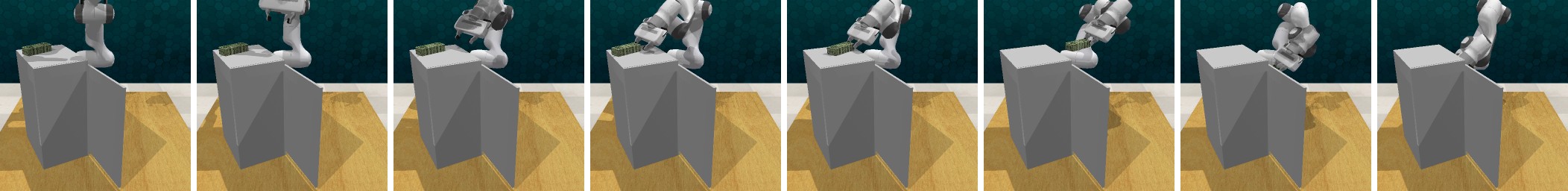}
  \vspace{-4pt}
  \caption{\textbf{Rollouts of \ours in simulation (continued).} Turn Tap, Place Wine, Close Jar and Put in Safe. Each row shows eight frames of one successful episode from the front camera, in order of time from left to right, with the task, the language instruction and the number of predicted keyframes above it.}
  \label{fig:rollouts-3}
\end{figure}

\begin{figure}[p]
  \raggedright
  \kfrow{Put in Cupboard}{put the chocolate jello in the cupboard}{5}{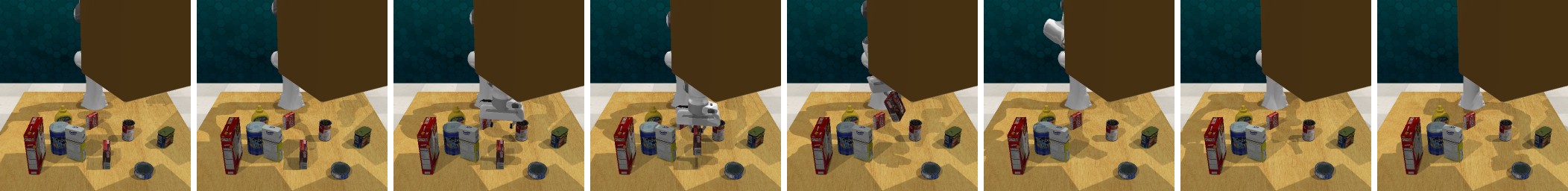}
  \kfrow{Put in Cupboard}{put the strawberry jello in the cupboard}{5}{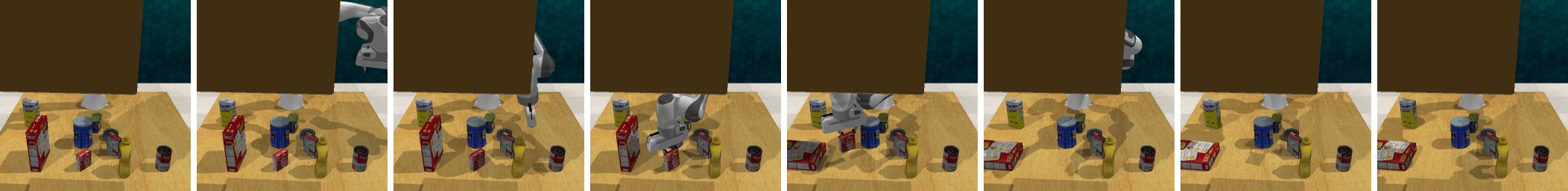}
  \kfrow{Sort Shape}{put the star in the shape sorter}{5}{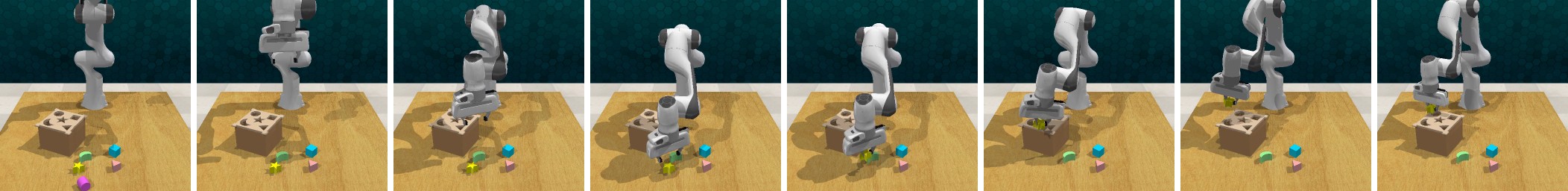}
  \kfrow{Sort Shape}{put the cylinder in the shape sorter}{15}{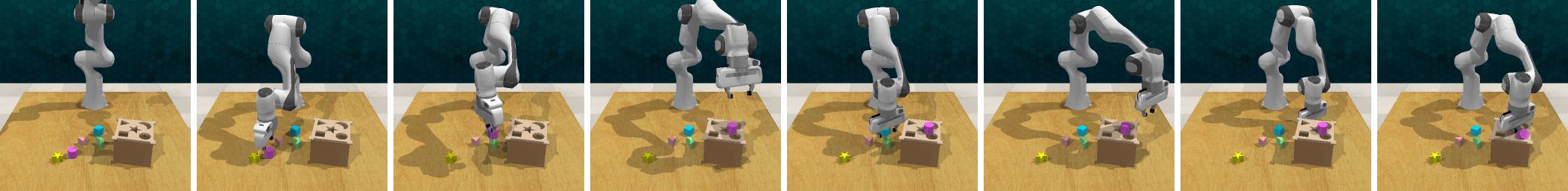}
  \kfrow{Screw Bulb}{screw in the olive light bulb}{6}{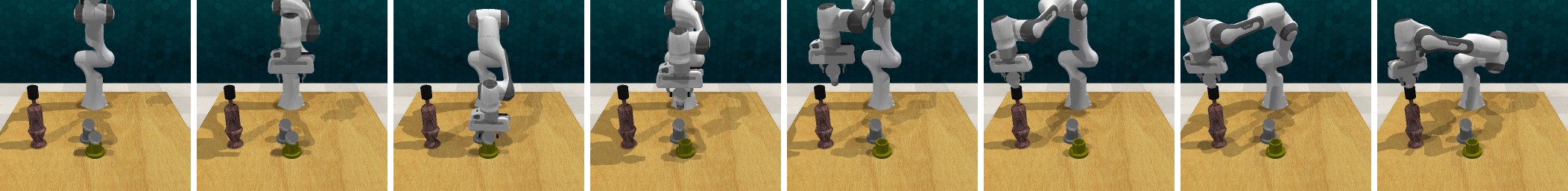}
  \kfrow{Screw Bulb}{screw in the rose light bulb}{6}{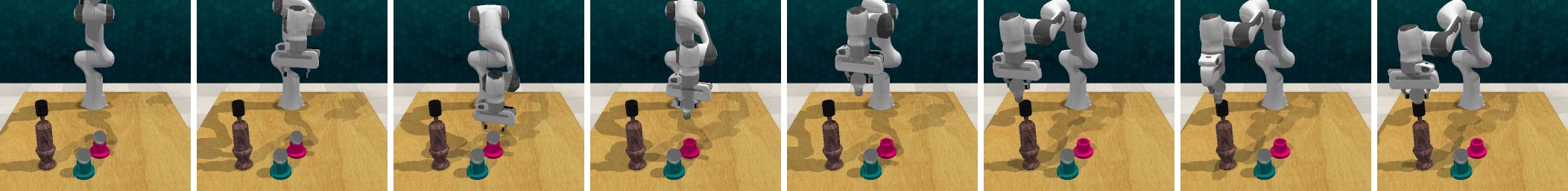}
  \kfrow{Insert Peg}{put the ring on the green spoke}{5}{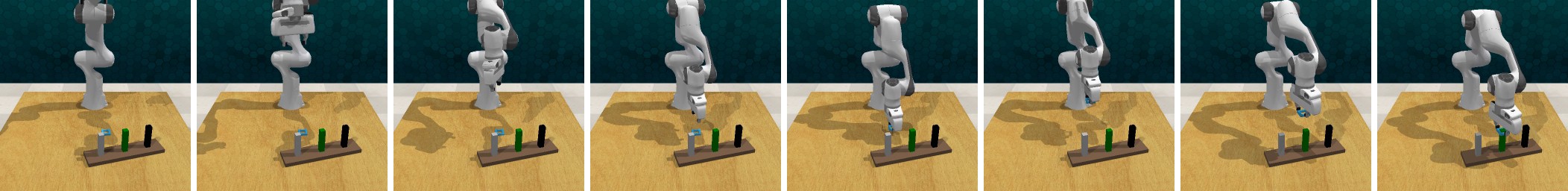}
  \kfrow{Insert Peg}{put the ring on the cyan spoke}{17}{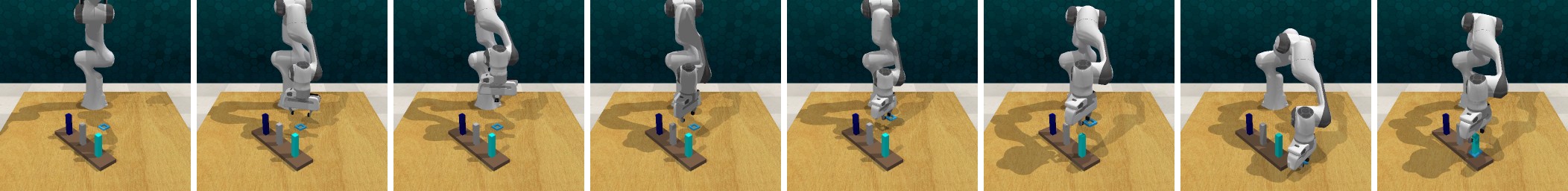}
  \vspace{-4pt}
  \caption{\textbf{Rollouts of \ours in simulation (continued).} Put in Cupboard, Sort Shape, Screw Bulb and Insert Peg. Each row shows eight frames of one successful episode from the front camera, in order of time from left to right, with the task, the language instruction and the number of predicted keyframes above it.}
  \label{fig:rollouts-4}
\end{figure}

\Cref{fig:rollouts-1,fig:rollouts-2,fig:rollouts-3,fig:rollouts-4} show successful episodes of \ours on 15 tasks of RLBench-18, in addition to the two episodes of \cref{fig:sim}.
Each task has two episodes with different language instructions, and Put in Drawer and Place Wine have one episode here and the other one in \cref{fig:sim}.
Each row shows eight frames of one episode from the front camera, in order of time.
Most episodes take 2 to 6 keyframes.
The two Put in Drawer episodes take 12 keyframes, one Sort Shape episode takes 15 and one Insert Peg episode takes 17.
We do not show Place Cups, Stack Blocks and Stack Cups, on which \ours succeeds in at most 2\% of the episodes (\cref{tab:rlbench}).

\clearpage
\section{Real-robot rollouts}
\label{app:real-rollouts}

\begin{figure}[!ht]
  \raggedright
  \kfpair{Cube}{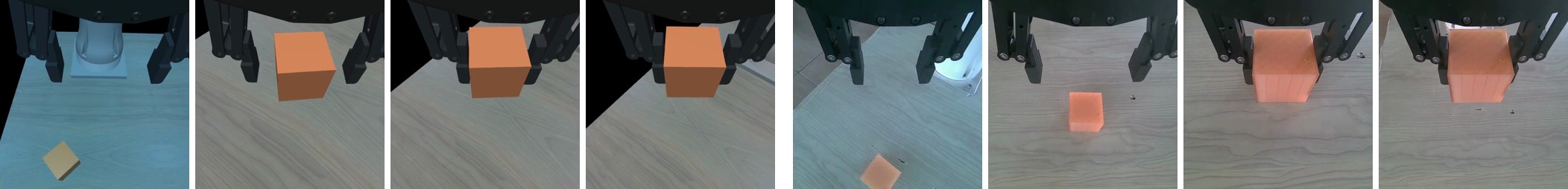}
  \kfpair{Carrot}{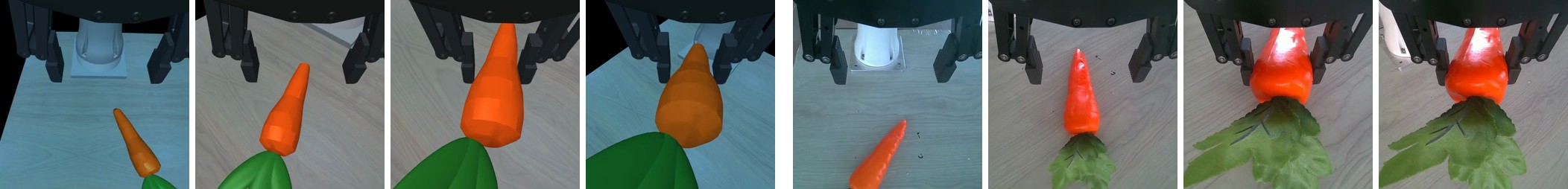}
  \kfpair{Banana}{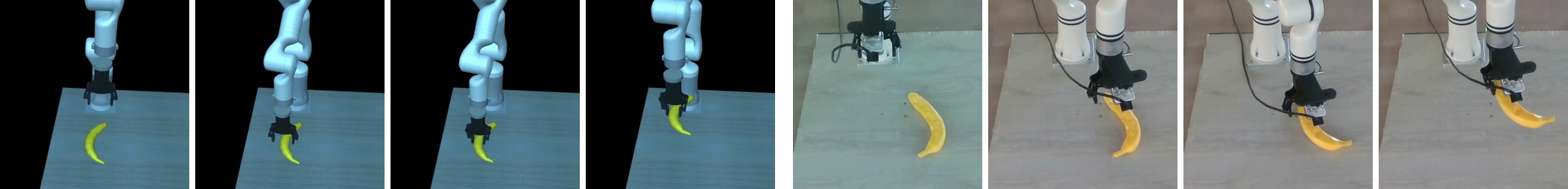}
  \kfpair{Chili}{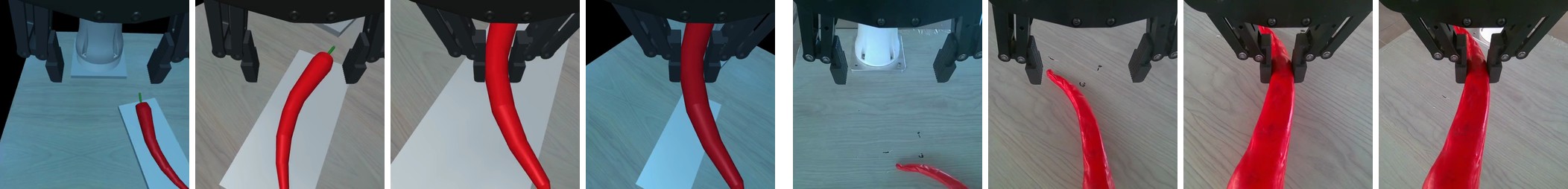}
  \vspace{-4pt}
  \caption{\textbf{Rollouts of \ours in the digital twin and on the real robot.} For each object, the left four frames show one episode in the MuJoCo twin and the right four frames show one trial on the physical RM75 arm, from the front camera (first row) and the wrist camera (second row), at equal time intervals from the start to the end of the episode.}
  \label{fig:s2r}
\end{figure}

\begin{figure}[p]
  \raggedright
  \kfrowr{\textbf{Cube}}{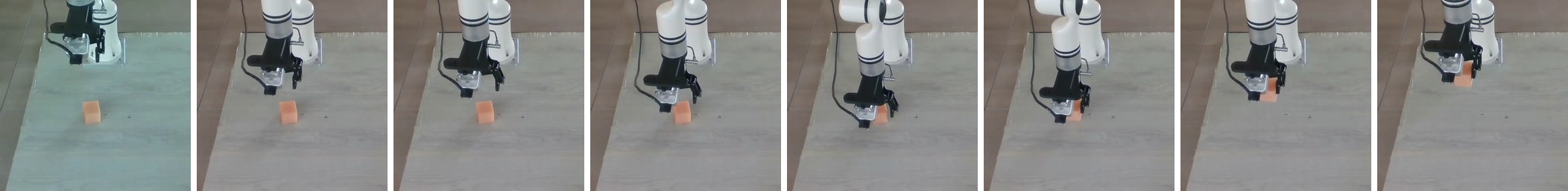}
  \kfrowr{\textbf{Cube} (failure: the cube slips out of the gripper during the lift)}{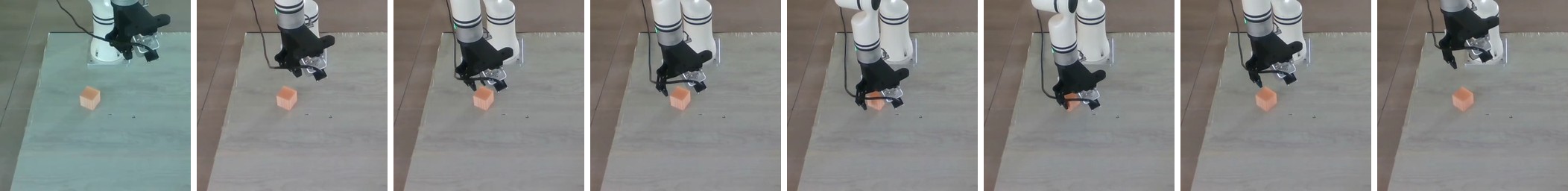}
  \kfrowr{\textbf{Carrot}}{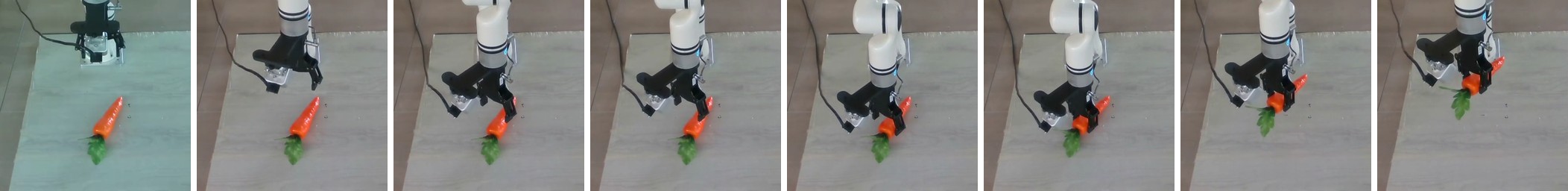}
  \kfrowr{\textbf{Carrot}}{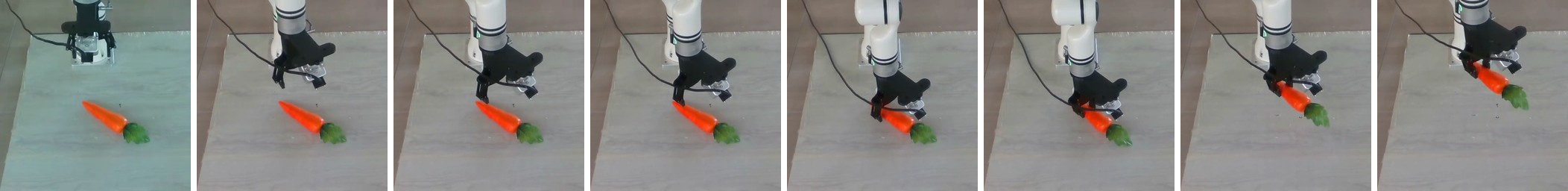}
  \kfrowr{\textbf{Banana}}{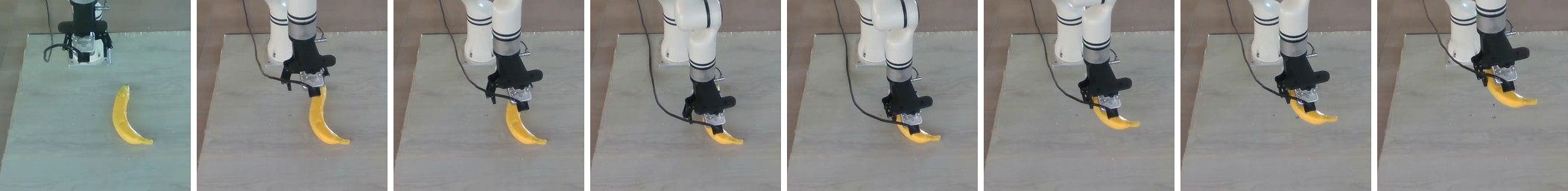}
  \kfrowr{\textbf{Banana} (failure: the banana slips out of the gripper after the lift)}{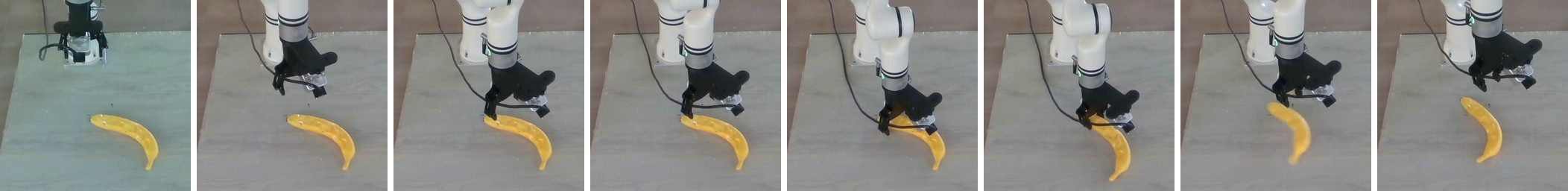}
  \kfrowr{\textbf{Chili}}{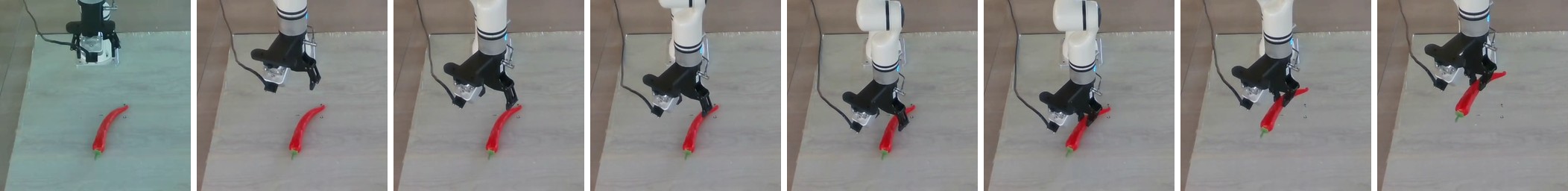}
  \kfrowr{\textbf{Chili}}{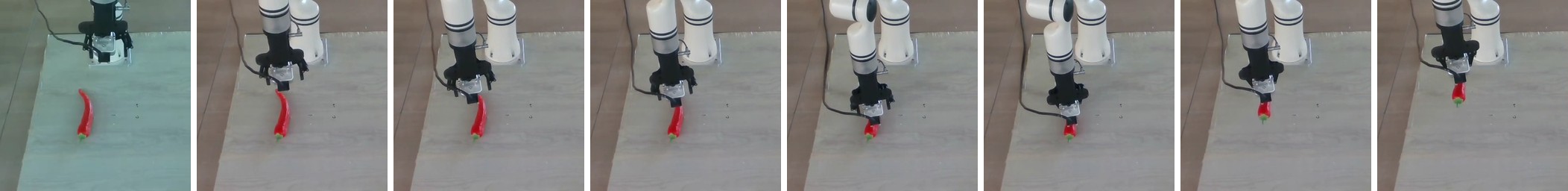}
  \vspace{-4pt}
  \caption{\textbf{More trials of \ours on the real robot.} Eight trials on the physical RM75 arm, two per object, from the front camera. Each row shows eight frames at equal time intervals from the start to the end of the trial, from left to right, with the object above it. These trials are different from those of the sim-to-real figure.}
  \label{fig:real-trials}
\end{figure}

\Cref{fig:s2r} shows one episode in the MuJoCo digital twin and one trial on the physical RM75 arm for each of the four objects of the sim-to-real experiment.
\Cref{fig:real-trials} shows eight other trials on the physical arm, two of which fail because the object slips out of the gripper.
The trials are selected, so their number does not indicate a success rate.

